\RequirePackage{fix-cm}
\documentclass[10pt]{njulink}

\usepackage{pifont}
\definecolor{LWHeader}{HTML}{F4F5F7}
\definecolor{LWOurs}{HTML}{F0EBF8}
\definecolor{LWAccent}{HTML}{56416F}
\definecolor{LWNeutral}{HTML}{EEF0F3}

\definecolor{LWAction}{HTML}{86C9F4}
\definecolor{LWMemory}{HTML}{9EDAA5}
\definecolor{LWPhysics}{HTML}{F8A9BC}
\definecolor{LWCausal}{HTML}{F0C66A}
\definecolor{LWEvolution}{HTML}{BCA5EB}
\definecolor{LWRevisit}{HTML}{FFC58F}

\definecolor{PromptNavy}{HTML}{355C7D}
\definecolor{PromptPurple}{HTML}{8064A2}
\definecolor{PromptBlueBG}{HTML}{F4F8FB}
\definecolor{PromptPurpleBG}{HTML}{F8F5FB}

\newtcolorbox{rewritepromptbox}[1][]{
  enhanced,
  breakable,
  colback=PromptBlueBG,
  colframe=PromptNavy,
  coltitle=black,
  fonttitle=\bfseries\small,
  title={#1},
  boxrule=0.6pt,
  arc=2pt,
  left=7pt,
  right=7pt,
  top=6pt,
  bottom=6pt,
  before skip=6pt,
  after skip=8pt,
  fontupper=\footnotesize
}

\newtcolorbox{verifypromptbox}[1][]{
  enhanced,
  breakable,
  colback=PromptPurpleBG,
  colframe=PromptPurple,
  coltitle=black,
  fonttitle=\bfseries\small,
  title={#1},
  boxrule=0.6pt,
  arc=2pt,
  left=7pt,
  right=7pt,
  top=6pt,
  bottom=6pt,
  before skip=6pt,
  after skip=8pt,
  fontupper=\footnotesize
}

\newcommand{\styledcontents}[1]{%
  \begingroup
  \setcounter{tocdepth}{2}
  \linespread{1}\sffamily\fontsize{10.5}{14}\selectfont\color{LinkPurple}
  \setlength{\parskip}{0pt}
  \hypersetup{linkcolor=LinkPurple}
  \let\contentslineOriginal\contentsline
  \renewcommand{\contentsline}[4]{%
    \contentslineOriginal{##1}{\sffamily\color{LinkPurple}##2}%
      {\sffamily\color{LinkPurple}##3}{##4}}
  #1%
  \endgroup
}
\makeatletter
\newcommand{\appendixcontents}{%
  \section*{Appendix Contents}%
  \@starttoc{atoc}}
\newcommand{\startappendixentries}{%
  \let\paper@addcontentsline\addcontentsline
  \renewcommand{\addcontentsline}[3]{%
    \paper@addcontentsline{##1}{##2}{##3}%
    \ifstrequal{##1}{toc}{\paper@addcontentsline{atoc}{##2}{##3}}{}}}
\makeatother

\newcommand{\benchfull}{Omni Agents' Last Exam}
\newcommand{\benchname}{OmniALE}
\newcommand{\envimage}{\texttt{omniale:v1.0}}

\newcommand{\numtasks}{88}
\newcommand{\numdomains}{8}
\newcommand{\numlocalmodels}{24}
\newcommand{\nummodels}{17}

\newcommand{\code}[1]{\nolinkurl{#1}}

\definecolor{BarTrack}{HTML}{ECEFF5}

\definecolor{ModOmniBG}{HTML}{F3E8FF}\definecolor{ModOmniFG}{HTML}{6B21A8}
\definecolor{ModVidBG}{HTML}{E0F2FE}\definecolor{ModVidFG}{HTML}{0369A1}
\definecolor{ModVisBG}{HTML}{F1F5F9}\definecolor{ModVisFG}{HTML}{475569}

\definecolor{BarOpenAI1}{HTML}{1B222C}
\definecolor{BarOpenAI2}{HTML}{34475E}
\definecolor{BarOpenAI3}{HTML}{4B718B}
\definecolor{BarClaude}{HTML}{C87854}
\definecolor{BarClaude1}{HTML}{B85D38}
\definecolor{BarClaude2}{HTML}{C87854}
\definecolor{BarClaude3}{HTML}{DA9576}
\definecolor{BarGemini}{HTML}{427EEB}
\definecolor{BarMiniMax}{HTML}{D95656}
\definecolor{BarKimi}{HTML}{1F2C3D}
\definecolor{BarHunyuan}{HTML}{1D6AE5}
\definecolor{BarQwen}{HTML}{6B4CE6}
\definecolor{BarQwenLt}{HTML}{8E73E8}
\definecolor{BarDeepSeek}{HTML}{4C6CF0}
\definecolor{BarZhipu}{HTML}{4C55D8}
\definecolor{BarDoubao}{HTML}{1885BD}
\definecolor{BarMiMo}{HTML}{4A627C}

\newcommand{\vendoricon}[1]{%
  \raisebox{-0.22em}{\includegraphics[height=1.08em]{figures/icons/#1.png}}\hspace{3.5pt}%
}

\DeclareRobustCommand{\modpill}[3]{%
  \tikz[baseline=(m.base)]{%
    \node[rounded corners=1.8pt, fill=#2, text=#3, inner xsep=2.6pt, inner ysep=1.0pt,
          font=\fontsize{6.2}{7}\selectfont\sffamily\bfseries] (m) {#1};%
  }%
}
\DeclareRobustCommand{\modOmni}{\modpill{Omni}{ModOmniBG}{ModOmniFG}}
\DeclareRobustCommand{\modVid}{\modpill{Vid}{ModVidBG}{ModVidFG}}
\DeclareRobustCommand{\modVis}{\modpill{Vis}{ModVisBG}{ModVisFG}}

\newcommand{\scorebar}[3]{%
  \makebox[21pt][r]{#3{#1}}\hspace{4pt}%
  \tikz[baseline=-0.32ex]{%
    \pgfmathsetmacro{\bw}{min(36, max(2, #1/70*36))}%
    \fill[BarTrack, rounded corners=1.3pt] (0,0) rectangle (36pt, 4.3pt);%
    \fill[#2, rounded corners=1.3pt] (0,0) rectangle (\bw pt, 4.3pt);%
  }%
}

\DeclareCaptionFont{omnicomp}{\fontsize{8.1}{9.93}\selectfont}
\renewcommand{\linkbrand}{}

\renewcommand{\arraystretch}{1.10}


\njulinksetup{
  type={},
  short-title={Omni Agents' Last Exam},
  subtitle={},
  logo={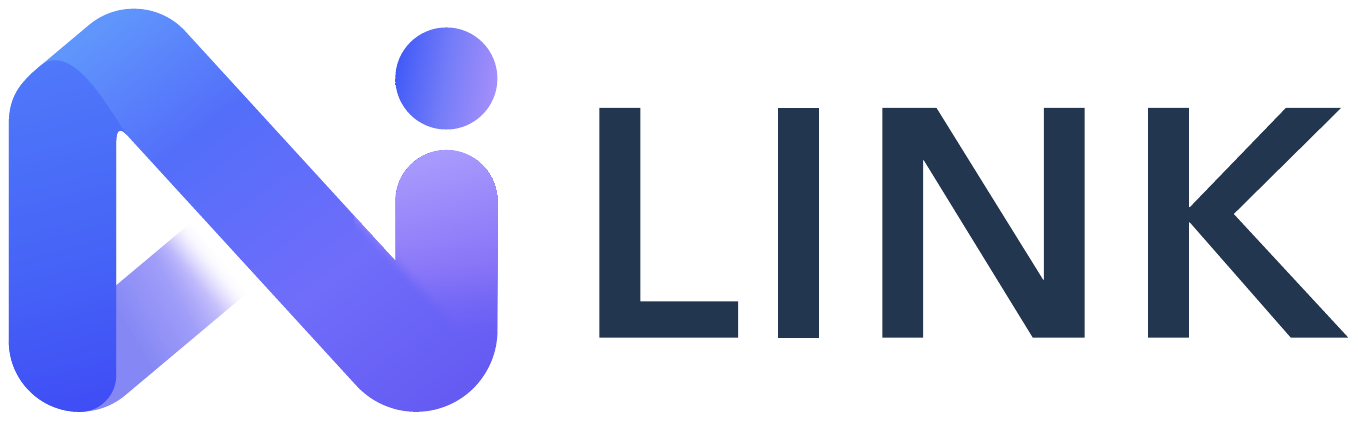},
  partner-logo={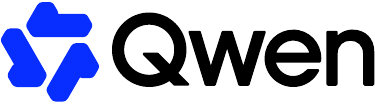},
  partner-logo-height={6.6mm}
}
\title{Omni Agents' Last Exam}
\author[1,*]{Jiahao Wang}
\author[1,*]{Yize Zhang}
\author[1,*]{Yukai Huang}
\author[1,*]{Tong Wu}
\author[2,*]{Qize Yang}
\author[1]{Jiafu Tang}
\author[1]{Zhongmou Ji}
\author[1]{Jiaming Wang}
\author[1]{An Ping}
\author[1]{Junxian Zhang}
\author[1]{Yinlong Zhou}
\author[1]{Siyi Xie}
\author[1]{Bofan Hua}
\author[1]{Yiyan Ji}
\author[1]{Jiangtao Wu}
\author[2]{Yuxuan Wang}
\author[2]{Jin Xu}
\author[2]{Dayiheng Liu}
\author[1,\dagger]{Jiaheng Liu}
\affiliation[1]{NJU-LINK Lab, Nanjing University}
\affiliation[2]{Alibaba Token Hub, Alibaba Group}
\newcommand{\projecturl}{https://nju-link.github.io/OmniALE}
\newcommand{\githuburl}{https://github.com/NJU-LINK/OmniALE}
\metadata{%
  {\normalsize\njulinkmailicon\enspace\email{jiahaowang@smail.nju.edu.cn}\quad\email{liujiaheng@nju.edu.cn}}\\[3pt]
  {\normalsize\textcolor{black}{\faGlobe}\enspace\resourceurl{\projecturl}\qquad\textcolor{black}{\faGithub}\enspace\resourceurl{\githuburl}}%
}
\makeatletter
\newcommand{\pfirstfootnote}[1]{%
  \begingroup
  \def\@thefnmark{}%
  \long\def\@makefntext##1{\noindent##1}%
  \NoHyper\@footnotetext{#1}\endNoHyper
  \endgroup
}
\makeatother
\abstract{%
While multimodal foundation models and autonomous agents advance rapidly in joint audio-visual perception and tool execution, their ability to independently complete real-world professional audio-visual workflows remains largely unexplored.
Existing benchmarks focus mainly on audio-visual question answering, software tasks without joint audio-visual necessity, or isolated media edits, failing to capture the interdependent decisions and production standards required in practice.
To bridge this gap, we introduce \textbf{\benchfull{} (\benchname{})}, a benchmark of \numtasks{} long-horizon professional audio-visual tasks across \numdomains{} domains, where both sound and vision are essential to delivering production-ready artifacts.
All agents operate in a unified GPU environment with professional media software and \numlocalmodels{} local specialist models.
Host-side verifiers grade deliverables via integrity checks, project re-rendering, deterministic metrics, and multimodal judging.
Across three rounds of \nummodels{} frontier model--harness configurations, top-ranked Claude Opus~5.6 averages only \textbf{62.34/100}; 70.5\% of zero scores stem from missing deliverables or failed verification gates, while perception and understanding remain the leading error source.
}

\begin{document}
\maketitle
\pfirstfootnote{$^*$~Equal contribution\qquad$^\dagger$~Corresponding author}
\enlargethispage{20pt}

\vspace*{\fill}
{\setlength{\intextsep}{0pt}
\begin{figure}[H]
  \centering
  \captionsetup{skip=4.5pt,font=omnicomp}
  \includegraphics[width=\textwidth]{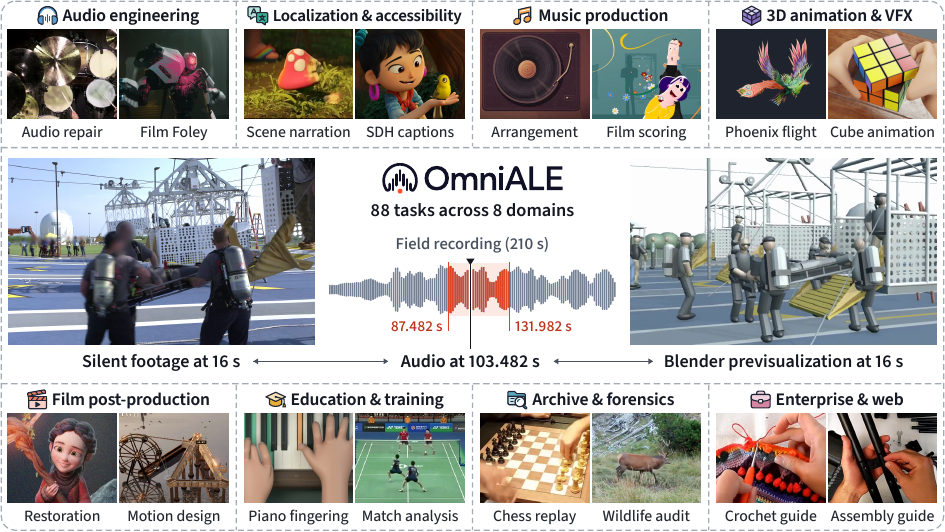}
  \caption{\textbf{\benchname{} tasks across eight professional domains.} Each pair shows one domain (\Cref{tab:domain_summary}). To recreate a 44.5\,s evacuation drill in Blender, the agent finds matching audio (red) in a 210\,s recording, with the black playhead aligning both 16\,s frames to 103.482\,s. Deliverables include a build script, editable scene, synchronized video, and timing report.}
  \label{fig:teaser}
\end{figure}}

\clearpage

\section{Introduction}
\label{sec:introduction}

Frontier AI systems are evolving along two converging axes: multimodal large language models are moving from vision-language integration toward native omni-modal perception across text, audio, and video~\citep{fu2025vita15,xu2025qwen25omni,comanici2025gemini25,xu2025qwen3omni,openai2026astra63}, while autonomous agents are scaling to long-horizon planning and tool execution in real software environments~\citep{yao2023react,yang2024sweagent,wang2025openhands,openai2026codex,anthropic2026claudecode}. In real audio-visual professions, however, practitioners expect far more than identifying a sound or describing a clip; they require finished deliverables ready for production use. Sound designers assemble and mix audio to picture, localization teams deliver synchronized subtitles and dubbing, music and film specialists review performances and edit footage, and archival analysts produce evidence-backed reports. Across these workflows, recognizing an audio-visual cue does not guarantee a usable outcome: an agent must make interdependent professional decisions, operate domain tools, and verify that the final output meets production standards (\Cref{fig:teaser}).

Currently, evaluating whether autonomous agents can independently complete real-world professional audio-visual workflows remains an open challenge. Existing benchmarks either focus on audio-visual perception and agentic question answering that stop at textual responses~\citep{zhou2025dailyomni,hong2025worldsense,li2025omnivideobench,li2026omnigaia,kurpath2025longshotbench}, evaluate software-based execution without isolating workflows where both sound and vision are indispensable~\citep{jimenez2024swebench,xie2024osworld,merrill2026terminalbench,sun2026ale}, or target isolated file processing and single-stage video editing~\citep{heo2026mmtb,gupta2026timelinebench,cao2026agenticvbench,liu2026frontiercutbench}. Consequently, they lack the coupled audio-visual complexity, interdependent professional decision-making, and production-grade deliverable verification required to evaluate end-to-end audio-visual agents.

To bridge this gap, we introduce \textbf{\benchfull{} (\benchname{})}, a benchmark of \numtasks{} long-horizon professional audio-visual workflows across \numdomains{} domains (\Cref{fig:teaser}). Grounded in practitioner needs, \benchname{} treats each task as a self-contained professional brief specifying source materials, constraints, and acceptance criteria, where both sound and vision are essential to completing the workflow. Its intrinsic difficulty stems from cross-modal integration, multi-asset coordination, and interdependent professional decisions spanning speech, non-speech acoustics, music, and video, rather than merely extending media duration or stacking steps: early errors in perception or judgment propagate through the workflow and affect the final deliverable. To evaluate comprehensive agent capability in realistic settings, we provide a unified GPU execution environment equipped with professional media software and \numlocalmodels{} local specialist models; agents autonomously decide how to gather information, invoke tools, execute the workflow, and verify their outputs, while an isolated host-side verifier grades the submitted deliverables using integrity checks, deterministic domain metrics, and multimodal judging. Paired with three-round evaluation and trajectory diagnostics across \nummodels{} frontier configurations, \benchname{} reveals capability gaps and why multimodal understanding still falls short of production delivery.

In summary, our key contributions are:
\begin{itemize}[itemsep=2pt,topsep=3pt,parsep=0pt]
    \item \textbf{Benchmark.} We introduce \benchname{}, \numtasks{} long-horizon workflows across \numdomains{} audio-visual professions, each enforcing workflow-level audio-visual necessity, two-pass human annotation and review, and production-ready deliverables.
    \item \textbf{Unified Runtime and Verification.} We release an isolated GPU container combining professional media software, an on-demand virtual desktop, and \numlocalmodels{} local specialist model deployments, paired with a three-layer host verifier integrating submission integrity and project re-rendering gates, deterministic metrics, and MLLM judging.
    \item \textbf{Empirical Evaluation and Diagnostics.} We evaluate \nummodels{} frontier model--harness configurations across three independent rounds, characterizing the performance gap between the top nine and remaining eight configurations, compute-efficiency and harness trade-offs, zero-score root causes, trajectory-level error attribution, cross-round stability, and compliance.
\end{itemize}

\par\ifdim\dimexpr\pagegoal-\pagetotal\relax<8\baselineskip
  \newpage
\fi
\section{Related Work}
\label{sec:related_work}

\subsection{Omni-Modal Perception and Agentic QA Benchmarks}
\label{sec:rw_omni_qa}

With the rise of native omni-modal models, audio-visual evaluation expands from single-modality recognition to multimodal benchmarks requiring joint auditory and visual reasoning~\citep{fu2025videomme,li2024omnibench}. Recent benchmarks strengthen cross-modal dependence and long-horizon retrieval: Daily-Omni, WorldSense, and OmniVideoBench construct audio-visual questions resistant to single-modality shortcuts~\citep{zhou2025dailyomni,hong2025worldsense,li2025omnivideobench}, while OmniGAIA, Agentic-MME, and LongShOTBench introduce multi-step tool use and long-video evidence search~\citep{li2026omnigaia,wei2026agentic,kurpath2025longshotbench}. However, evaluation still stops at textual answers and leaves open whether models can act on retrieved evidence in real environments. In contrast, \benchname{} evaluates production-ready deliverables directly.

\subsection{Native-Runtime Long-Horizon Agent Benchmarks}
\label{sec:rw_native_agents}

Autonomous agent evaluation shifts from static offline question answering to verifying final artifacts and system states in live execution environments. SWE-bench and MLE-bench test code patches and held-out predictions~\citep{jimenez2024swebench,chan2025mlebench}; Terminal-Bench, WebArena, VisualWebArena, and OSWorld inspect environment state changes across shells, browsers, and desktop applications~\citep{merrill2026terminalbench,zhou2024webarena,koh2024visualwebarena,xie2024osworld,yuan2026osworld2}; and TheAgentCompany and Agents' Last Exam extend evaluation to cross-industry professional workflows and software deliverables~\citep{xu2024theagentcompany,sun2026ale,ale2026leaderboard}. Yet these benchmarks remain dominated by text, code, or static interfaces. \benchname{} retains deliverable-based evaluation in native environments while focusing specifically on professional workflows where both sound and vision are indispensable.

\subsection{Audio-Visual and Media Production Benchmarks}
\label{sec:rw_media_prod}

Recent studies examine the execution capabilities of multimodal agents in media processing and video post-production. MMTB evaluates terminal agents on multimedia analysis, transformation, and synchronization~\citep{heo2026mmtb}; Timeline-Bench and AgenticVBench target video post-production, assessing shot selection, timeline assembly, and multi-stage edits~\citep{gupta2026timelinebench,cao2026agenticvbench}; and FrontierCutBench combines footage editing with programmatic video creation~\citep{liu2026frontiercutbench}. Nevertheless, existing suites remain concentrated on file manipulation or video editing, offering limited coverage of sound engineering, music production, 3D audio-visual synchronization, accessible localization, and acoustic forensics. \benchname{} broadens evaluation across \numdomains{} professional audio-visual domains and assesses end-to-end production deliverables (\Cref{tab:benchmark_comparison}).

\begin{table}[t]
  \centering
  \captionsetup{skip=3.5pt,font=omnicomp,justification=raggedright,singlelinecheck=false}
  \definecolor{OAblue}{HTML}{EAF1FA}
  \definecolor{OAmint}{HTML}{E5F4F0}
  \definecolor{OAlilac}{HTML}{E6DFFA}
  \newcommand{\OAref}[2]{\hyperlink{cite.#1}{\textcolor{black}{#2}}}
  \newcommand{\OAgroup}[2]{\rowcolor{#1}\multicolumn{7}{l}{\textcolor{LinkNavy}{\bfseries #2}}\\}
  \DeclareRobustCommand{\dicon}[1]{\textcolor{LinkNavy}{\fontsize{8.0}{8.0}\selectfont #1}}
  \DeclareRobustCommand{\dV}{\dicon{\faFilm}}
  \DeclareRobustCommand{\dA}{\dicon{\faVolumeUp}}
  \DeclareRobustCommand{\dP}{\dicon{\faLayerGroup}}
  \DeclareRobustCommand{\dS}{\dicon{\faClosedCaptioning}}
  \DeclareRobustCommand{\dC}{\dicon{\faCode}}
  \DeclareRobustCommand{\dW}{\dicon{\faGlobe}}
  \DeclareRobustCommand{\dJ}{\textcolor{LinkNavy}{\raisebox{0.08ex}{\fontsize{8.0}{8.0}\selectfont\sffamily\bfseries\{\}}}}
  \DeclareRobustCommand{\dT}{\dicon{\faIcon{file-alt}}}
  \newcommand{\dgap}{\hspace{3.6pt}}
  \caption[Comparison of \benchname{} with existing benchmarks.]{\textbf{Comparison of \benchname{} with existing benchmarks.}
  \textbf{Size}: tasks or QA samples. \textbf{Video} and \textbf{Audio}: distinct media sources for QA benchmarks and standalone input files per task otherwise.
  \textbf{AV Domains}: professional domains with at least one non-QA task whose inputs contain both audio and visual content.
  \textbf{Multi-App Projects}: tasks that require agents to use at least two professional applications and submit editable project files.
  \textbf{Deliverables}: \dV~Video, \dA~Audio, \dP~Editable projects, \dS~Subtitles, \dC~Code, \dW~Web, \dJ~JSON, \dT~Text (QA, reports, documents).}
  \label{tab:benchmark_comparison}
  \fontsize{7.8}{9.3}\selectfont
  \setlength{\tabcolsep}{1.5pt}
  \setlength{\aboverulesep}{0pt}\setlength{\belowrulesep}{0pt}
  \setlength{\extrarowheight}{0.4pt}
  \renewcommand{\arraystretch}{1.13}
  \newcommand{\OAw}[1]{\dimexpr#1\linewidth-2\tabcolsep\relax}
  \newcolumntype{K}[1]{>{\centering\arraybackslash}m{\OAw{#1}}}
  \newcolumntype{L}[1]{>{\raggedright\arraybackslash}m{\OAw{#1}}}
  \begin{tabular}{L{.200}K{.076}K{.068}K{.068}K{.124}K{.172}K{.292}}
    \toprule
    \rowcolor{LinkPanel}
    \textbf{Benchmark} & \textbf{Size} & \textbf{Video} & \textbf{Audio} & \textbf{AV Domains} & \textbf{Multi-App Projects} & \textbf{Deliverables} \\
    \midrule
    \OAgroup{OAblue}{Omni-Modal Perception and Agentic QA Benchmarks}
    \OAref{li2025omnivideobench}{OmniVideoBench} & 1,000 & 628 & 0 & 0 & 0 & \dT \\
    \rowcolor{OAblue!32}\OAref{li2026omnigaia}{OmniGAIA} & 360 & 246 & 216 & 0 & 0 & \dT \\
    \OAref{kurpath2025longshotbench}{LongShOTBench} & 3,401 & 274 & 0 & 0 & 0 & \dT \\
    \OAgroup{LinkLavender}{Native-Runtime Long-Horizon Agent Benchmarks}
    \OAref{merrill2026terminalbench}{Terminal-Bench 4.1} & 66 & 0 & 1 & 0 & 0 & \dP\dgap\dC\dgap\dW\dgap\dJ\dgap\dT \\
    \rowcolor{LinkLavender!50}\OAref{yuan2026osworld2}{OSWorld 2.1} & 108 & 27 & 15 & 2 & 3 & \dV\dgap\dA\dgap\dP\dgap\dS\dgap\dC\dgap\dW\dgap\dT \\
    \OAref{sun2026ale}{ALE v1.1} & 122 & 5 & 2 & 1 & 1 & \dV\dgap\dA\dgap\dP\dgap\dC\dgap\dJ\dgap\dT \\
    \OAgroup{OAmint}{Audio-Visual and Media Production Benchmarks}
    \OAref{cao2026agenticvbench}{AgenticVBench} & 100 & 649 & 5 & 2 & 0 & \dV\dgap\dA\dgap\dJ \\
    \rowcolor{OAmint!35}\OAref{liu2026frontiercutbench}{FrontierCutBench} & 225 & 625 & 45 & 2 & 0 & \dV\dgap\dP\dgap\dC \\
    \OAref{heo2026mmtb}{MMTB} & 105 & 207 & 198 & 7 & 0 & \dV\dgap\dA\dgap\dS\dgap\dC\dgap\dJ\dgap\dT \\
    \midrule
    \rowcolor{OAlilac}\rule[-3.5pt]{0pt}{13.0pt}\textbf{\benchname{} (Ours)} & \textbf{\numtasks{}} & \textbf{379} & \textbf{995} & \textbf{8} & \textbf{13} & \dV\dgap\dA\dgap\dP\dgap\dS\dgap\dC\dgap\dW\dgap\dJ\dgap\dT \\
    \bottomrule
  \end{tabular}
\end{table}

\par\ifdim\dimexpr\pagegoal-\pagetotal\relax<8\baselineskip
  \newpage
\fi

\section{\benchname{}}
\label{sec:benchmark}

\subsection{Design Principles and Task Formulation}
\label{sec:design_principles}

\benchname{} is built around four design principles.
\textbf{(1)~Professional Grounding.} Tasks originate from practical needs identified by domain experts, with explicit objectives, professional constraints, and delivery requirements.
\textbf{(2)~Workflow-Level Audio-Visual Necessity.} Both sound and vision must be essential to completing each workflow, even when only one modality is provided as input. For example, animating a piano performance from audio requires verifying visual key contact, while adding Foley to silent footage requires assessing acoustic plausibility and synchronization.
\textbf{(3)~Long-Horizon Decision Dependencies.} Task complexity arises from cross-modal reasoning, multi-source evidence integration, and interdependent professional decisions, rather than merely longer media or additional operations. Early errors can propagate through subsequent stages, requiring agents to revisit and refine their decisions.
\textbf{(4)~Verifiable Professional Deliverables.} Building on deliverable-based evaluation~\citep{sun2026ale,heo2026mmtb}, we assess the quality, functionality, and mutual consistency of submitted artifacts, ranging from synchronized media and editable projects to executable programs and forensic reports.

\paragraph{Task Formulation.}
We represent each task as \(T_i=(\mathcal{I}_i,\mathcal{M}_i,\mathcal{E},\mathcal{C}_i,V_i)\).
Given the brief \(\mathcal{I}_i\) and read-only materials \(\mathcal{M}_i\), the agent autonomously selects tools and execution strategies within the shared environment \(\mathcal{E}\) (\Cref{sec:environment}) to fulfill the output contract \(\mathcal{C}_i\).
The isolated host-side verifier \(V_i\) evaluates the resulting submission (\Cref{sec:eval_protocol}).

\subsection{Benchmark Construction and Quality Control}
\label{sec:construction}

\begin{figure}[H]
  \centering
  \includegraphics[width=\textwidth]{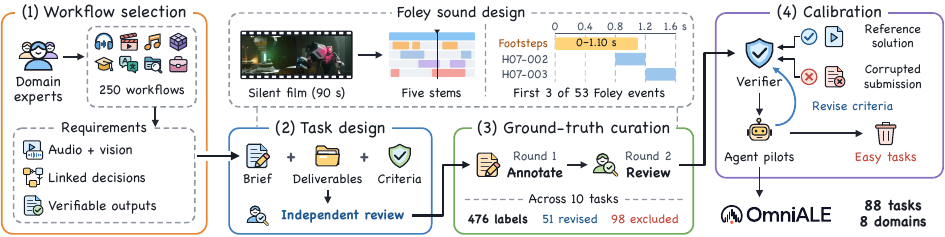}
  \caption{\textbf{Four-stage construction pipeline of \benchname{}.} Starting from 250 expert workflows, tasks undergo brief and deliverable design with independent review, ground-truth annotation followed by exhaustive review covering 476 labels across 10 audited tasks, and verifier calibration using reference, corrupted, and pilot runs. The top panel illustrates the 90\,s Foley task with five audio stems and the first three of 53 reference events.}
  \label{fig:construction}
\end{figure}
\paragraph{Workflow Collection and Task Design.}
We collected 250 candidate workflows from domain experts who identified recurring needs and challenges in their professional practice (\Cref{fig:construction}). Based on these requirements, our team assembled source materials, formulated task briefs, and defined deliverables and evaluation criteria. We retained workflows that require both auditory and visual information, involve multiple interdependent decisions, and produce independently verifiable outcomes. Independent reviewers examined each brief for ambiguity, missing evidence, and unstated requirements.

\paragraph{Ground-Truth Annotation and Review.}
We adopted a two-pass annotation protocol for all tasks. In the first pass, annotators examined the source media and produced a complete set of annotations following task-specific guidelines covering temporal boundaries, speaker identities, acoustic events, spatial relationships, and production requirements. In the second pass, reviewers checked every annotation against the source media, correcting inaccurate labels, resolving ambiguities, and excluding invalid entries. Across a documented subset of 10 tasks, all 476 initial annotations were reviewed, of which 51 (10.7\%) were revised and 98 (20.6\%) were excluded.

\paragraph{Validation and Difficulty Calibration.}
We tested reference solutions in the evaluation environment and calibrated verifiers using incomplete and deliberately corrupted submissions. For example, in a piano animation task, reusing the original input recording invalidates the entire submission, whereas decoupling the soundtrack from animated 3D key presses eliminates the 80-point animation component even when both video and audio appear plausible individually. For tasks requiring reusable programs, we additionally evaluated submissions on held-out media. We piloted candidate tasks with frontier agents, revised unreliable evaluation criteria, and removed tasks that consistently yielded near-perfect scores. The final benchmark comprises \numtasks{} tasks across eight professional domains; selection criteria and quality-control protocols appear in Appendix~\ref{app:curation}.

\subsection{Task Domains and Benchmark Statistics}
\label{sec:taxonomy}

\begin{figure}[t]
  \centering
  \includegraphics[width=\textwidth]{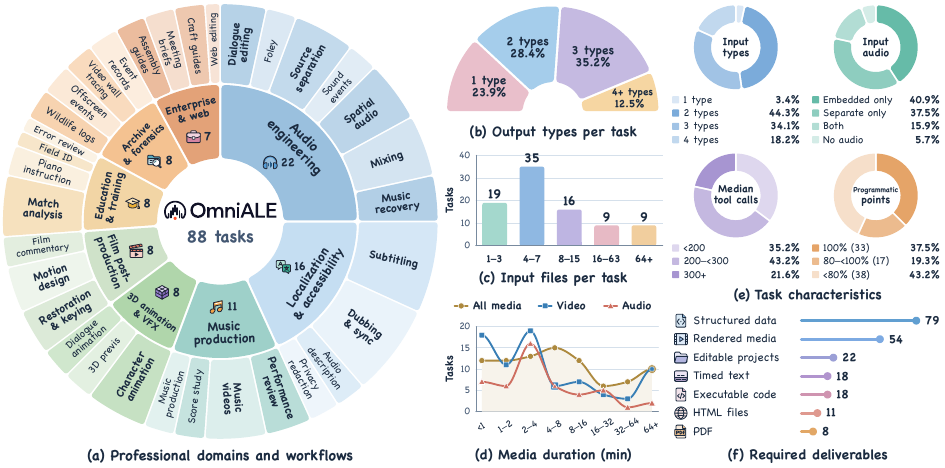}
  \caption{\textbf{Benchmark composition, media span, and deliverables in \benchname{}.} \textbf{(a)}~Sector angles show task counts across \numdomains{} domains and 33 workflows. \textbf{(b--c)}~Output types and input files per task. \textbf{(d)}~Media duration per task across all media (87), video (78), and standalone audio (47). \textbf{(e)}~Input types, audio sources, median tool calls per scored run, and programmatic point share. \textbf{(f)}~Tasks per deliverable type (multi-label).}
  \label{fig:stats}
\end{figure}

\benchname{} comprises \numtasks{} tasks spanning \numdomains{} professional domains and 33 workflow categories (\Cref{fig:stats}a), ranging from audio post-production and music performance to 3D animation, forensic investigation, and web operations. The tasks span both analytical and creative workflows, from reconstructing off-screen events using spatial audio and visual evidence to producing synchronized animations and editable soundtracks. Appendices~\ref{app:inventory} and~\ref{app:cards} give the full inventory and representative cards.

Input complexity, media span, and delivery requirements vary widely across the benchmark (\Cref{fig:stats}b--f). The \numtasks{} tasks bundle 2,140 input files, with a median of 6 and a maximum of 375 per task, and 96.6\% combine two or more input types. In one dialogue editing task, for example, agents must select from 360 alternative recordings by matching vocal identity, emotion, and intensity to visible performances. Media durations across tasks with media inputs span from 16 seconds to over 17 hours, with a median of 4.2\,min and 61.1 hours in total; audio arrives as embedded tracks (40.9\%), separate files (37.5\%), or both (15.9\%), alongside five tasks without input audio streams. Delivery requirements are equally diverse: 76.1\% of tasks require two or more distinct output types, including 79 requiring structured data, 54 requiring rendered media, 22 requiring editable native projects (13 across two distinct applications), 18 requiring timed text, 18 requiring executable code, 11 requiring HTML files, and 8 requiring PDF deliverables. Across verifiers, 37.5\% of tasks are graded purely programmatically.

\subsection{Unified Execution Environment and Specialist Tool Access}
\label{sec:environment}

\begin{figure}[t]
  \centering
  \includegraphics[width=\textwidth]{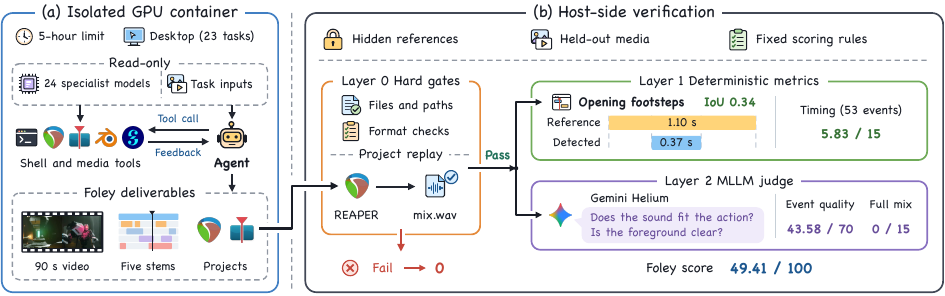}
  \caption{\textbf{Execution environment and three-layer host-side verification in \benchname{}.} \textbf{(a)}~Inside a five-hour isolated GPU container with an optional virtual desktop on 23 tasks, the agent uses mounted inputs, \numlocalmodels{} specialist models, and shell or media tools to produce Foley deliverables. \textbf{(b)}~Against hidden references, held-out media, and fixed rules, Layer~0 enforces format and REAPER project-replay gates where any failure scores zero. Layer~1 evaluates timing across 53 events for 5.83/15, matching 0.37\,s of the 1.10\,s opening footsteps reference at IoU~0.34, while Layer~2 uses Gemini Helium to score event quality at 43.58/70 and full mix at 0/15 for a 49.41/100 total.}
  \label{fig:architecture}
\end{figure}

To place agents under a common resource envelope, every run executes in the same Ubuntu GPU container with a five-hour wall-clock limit (\Cref{fig:architecture}a). The container provides pinned command-line utilities and professional applications for audio, video, 3D, music notation, and web production, including FFmpeg, Blender, REAPER, Shotcut, MuseScore, FluidSynth, and Chromium/Playwright. Agents may combine shell-based automation with headless or desktop-enabled applications, and 23 tasks additionally expose an on-demand Xvfb virtual desktop. Task inputs and specialist model weights are mounted read-only, while scratch and output directories are exposed through separate writable mounts. Ground-truth annotations, held-out test media, and evaluators with their dedicated model weights remain on the host side of the isolation boundary. Ordinary network access is available for documentation and dependency retrieval, but external perception services, additional general-purpose foundation models, and searches for source answers or reference solutions are prohibited. Container specifications, desktop action tools, and model configurations appear in Appendix~\ref{app:infra}.

\paragraph{Standardized Local Specialist Substrate.}
Professional audio-visual workflows often depend on operations that are either absent from, or unreliable in, a general-purpose agent model, including speech recognition and alignment, music transcription and source separation, speaker identification, audio-visual synchronization, visual detection and OCR, and speech synthesis. We therefore provide every agent with the same read-only collection of 24 locally deployed specialist models covering these capabilities. Each deployment pins weights and runtimes rather than hosted endpoints, excluding general-purpose language, vision-language, audio-language, or omni-modal foundation models.

This shared substrate removes variation in model availability, credentials, endpoint behavior, and package versions as confounds in agent comparison. At the same time, tool use remains an agent decision: agents must determine when a specialist is needed, invoke or script the corresponding runtime, and integrate its output into the final deliverable. We therefore evaluate both the base model's native audio-visual reasoning and its ability to orchestrate specialist capabilities, without imposing a fixed tool sequence or requiring every task to use the same models. The complete manifest and offline validation procedure are given in Appendix~\ref{app:tools}.

\subsection{Three-Layer Verification Protocol}
\label{sec:eval_protocol}

We evaluate submissions on the host side, outside the agent's writable workspace. Each task is associated with a frozen verifier contract that specifies required artifacts, integrity checks, deterministic metrics, perceptual criteria, and the aggregation rule. Verification proceeds across three hierarchical layers: Layer~0 gates downstream grading, after which Layer~1 and, where applicable, Layer~2 score the verified submission (\Cref{fig:architecture}b).

\paragraph{Layer~0: Submission Integrity and Reproducibility Gates.}
The verifier first checks required files, paths, codec and schema validity, portability, and cross-artifact consistency. For tasks requiring editable projects or replayable pipelines, it relocates the submission to a clean workspace and independently re-renders the project to verify that it reproduces the submitted masters and declared components. Under each task's verification contract, failing a hard submission or replay gate yields zero on the task or zeroes the gated component.

\paragraph{Layer~1: Deterministic Domain Metrics.}
After passing Layer~0, the verifier computes task-specific objective metrics from the submitted artifacts and hidden references. These include signal-level synchronization measures, note-onset or event-localization scores, loudness and structural checks, 3D kinematic constraints, and DOM or UI assertions. Programmatic checks account for at least 80\% of the available points in 50 of the \numtasks{} tasks, including 33 tasks scored entirely without model judges.

\paragraph{Layer~2: Perceptual and Editorial Assessment.}
For tasks containing perceptual or editorial criteria that deterministic metrics cannot adequately capture, the verifier invokes Gemini Helium (HIGH)~\citep{google2026gemini} as a multimodal judge against task-specific checklists. Because Gemini Helium natively processes audio, video, images, and text jointly, it evaluates criteria across modalities: acoustic realism, timbre continuity, and mix balance in Foley or audio repair; visual action readability, 3D posture clarity, and sign-language accuracy in rendered clips; and factual grounding or editorial layout in written reports, scores, and rendered PDF manuals.

For an agent configuration $A$ producing submission $y_i^{(k)}$ on task $T_i$ in trial $k$, let $\mathbf{d}_i^{(k)}$ and $\mathbf{j}_i^{(k)}$ denote the deterministic and perceptual sub-scores, and let $G_i(y_i^{(k)})\in\{0,1\}$ denote the Layer-0 gate. We define
\begin{equation}
\begin{aligned}
s_i^{(k)}(A)
&= G_i(y_i^{(k)})\,
F_i\!\left(\mathbf{d}_i^{(k)},\mathbf{j}_i^{(k)}\right), \\
S(A)
&= \frac{1}{|\mathcal{V}(A)|}
\sum_{(i,k)\in\mathcal{V}(A)}
s_i^{(k)}(A),
\end{aligned}
\label{eq:benchmark_score}
\end{equation}
where $F_i(\cdot)\in[0,100]$ is a task-specific aggregation function frozen before evaluation. Depending on the task, $F_i$ may use a weighted sum, a multiplicative compliance gate, a geometric mean, or deterministic metrics alone. The set $\mathcal{V}(A)$ contains completed task--trial evaluations; confirmed API or infrastructure failures remain null and are excluded rather than converted to zero. Worked verifier examples across three representative tasks and the MLLM judging protocol appear in Appendices~\ref{app:examples} and~\ref{app:blind_prompt}.

\par\ifdim\dimexpr\pagegoal-\pagetotal\relax<8\baselineskip
  \newpage
\fi
\section{Experiments}
\label{sec:experiments}

\subsection{Main Results}
\label{sec:main_results}

We evaluate 16 frontier models across \nummodels{} model--harness configurations: Claude Opus~5.6~\citep{anthropic2026opus56}, Claude Fable~5.2~\citep{anthropic2026fable52}, Claude Opus~5.5~\citep{anthropic2026opus}, GPT-6.3 Astra~\citep{openai2026astra63}, GPT-6.2 Astra, GPT-6.2 Sol~\citep{openai2026astra}, Gemini~4 Neon~\citep{google2026neon}, Gemini~4 Carbon~\citep{google2026carbon}, Qwen4-Max~\citep{alibaba2026qwen4max}, MiniMax~M4~\citep{minimax2026models}, Kimi~K3.1 Pro~\citep{moonshot2026kimi}, Hunyuan~Hy4~\citep{tencent2026hy4}, DeepSeek-V4.1-Flash-1017~\citep{deepseek2026flash} (hereafter DeepSeek-V4.1-Flash), GLM-5.4~\citep{zai2026glm}, MiMo-V2.6-Pro~\citep{xiaomi2026mimo}, and Doubao-Seed-2.1-Pro~\citep{volcengine2026models}. Nine configurations run in four vendor-provided harnesses, namely Claude Code~\citep{anthropic2026claudecode}, Codex~\citep{openai2026codex}, Antigravity CLI~\citep{google2026antigravity}, and Qoder CLI~\citep{qoder2026cli}. Eight configurations run under the fixed OpenCode harness~\citep{opencode2026cli}, pairing seven open-endpoint systems with GPT-6.2 Sol as a controlled harness reference. We use the highest reasoning setting available for each model. Appendix~\ref{app:setup} lists the pinned harness versions and describes the evaluation protocol.

\begin{table}[t]
  \centering
  \captionsetup{skip=4.5pt,font=omnicomp,justification=raggedright,singlelinecheck=false}
  \caption[\benchname{} three-round leaderboard across \nummodels{} model--harness configurations.]{\textbf{\benchname{} three-round leaderboard across \nummodels{} frontier model--harness configurations.} Results are grouped into \emph{Vendor-Native Agent Harnesses} and \emph{LLM Model Comparison} under fixed OpenCode. \textbf{Mod.}: native input modality (\modOmni~omni-modal, \modVid~video-language, \modVis~vision-language). \textbf{Effort}: highest official reasoning effort ($^*$binary toggle for MiMo-V2.6-Pro). \textbf{Mean Score}: three-round mean across \numtasks{} tasks (Eq.~\eqref{eq:benchmark_score}, bars scaled to 70). \textbf{R1 / R2 / R3}: per-round means. \textbf{Tokens}, \textbf{Turns}, and \textbf{Tools}: per-run mean total tokens (millions), agent turns, and deduplicated tool calls.}
  \label{tab:main_results}
  \scriptsize
  \setlength{\tabcolsep}{3.8pt}
  \renewcommand{\arraystretch}{1.18}
  \resizebox{\textwidth}{!}{%
  \begin{tabular}{l l c c l c r r r}
    \toprule
    \rowcolor{LinkPanel}
    \textbf{Model} & \textbf{Harness} & \textbf{Mod.} & \textbf{Effort} & \textbf{Mean Score} & \textbf{R1 / R2 / R3} & \textbf{Tokens} & \textbf{Turns} & \textbf{Tools} \\
    \midrule
    \rowcolor{LinkMint}
    \multicolumn{9}{l}{\textbf{Vendor-Native Agent Harnesses} \textnormal{(official CLI harnesses)}} \\
    \midrule
    \rowcolor{LinkLavender}
    \vendoricon{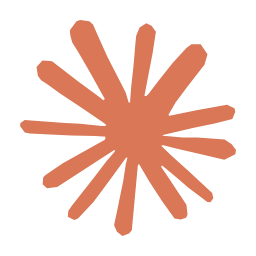}\textbf{Claude Opus 5.6} & Claude Code & \modVis & \texttt{max} & \scorebar{62.34}{BarClaude1}{\textbf} & 62.21 / 62.50 / 62.32 & 37.12M & 310.3 & 588.7 \\
    \vendoricon{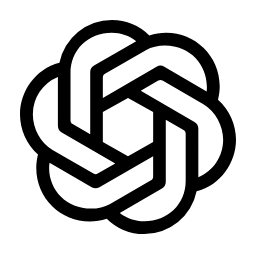}GPT-6.3 Astra & Codex & \modOmni & \texttt{max} & \scorebar{59.30}{BarOpenAI1}{\textnormal} & 57.23 / 60.31 / 60.36 & 23.98M & 181.2 & 253.8 \\
    \vendoricon{openai}GPT-6.2 Astra & Codex & \modVis & \texttt{max} & \scorebar{55.30}{BarOpenAI2}{\textnormal} & 55.27 / 55.99 / 54.64 & 19.20M & 141.4 & 139.5 \\
    \vendoricon{claude}Claude Fable 5.2 & Claude Code & \modVis & \texttt{max} & \scorebar{51.94}{BarClaude2}{\textnormal} & 51.30 / 51.58 / 52.92 & 31.45M & 210.5 & 266.4 \\
    \vendoricon{openai}GPT-6.2 Sol & Codex & \modVis & \texttt{max} & \scorebar{46.14}{BarOpenAI3}{\textnormal} & 45.68 / 46.89 / 45.85 & 17.39M & 95.0 & \textbf{94.0} \\
    \vendoricon{claude}Claude Opus 5.5 & Claude Code & \modVis & \texttt{max} & \scorebar{42.46}{BarClaude3}{\textnormal} & 41.20 / 42.78 / 43.41 & 25.82M & 220.5 & 249.6 \\
    \vendoricon{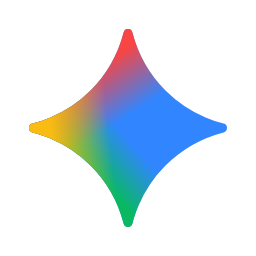}Gemini 4 Neon & Antigravity CLI & \modOmni & \texttt{xhigh} & \scorebar{40.84}{BarGemini}{\textnormal} & 41.44 / 40.21 / 40.86 & \textbf{16.66M} & \textbf{85.4} & 144.3 \\
    \vendoricon{gemini}Gemini 4 Carbon & Antigravity CLI & \modOmni & \texttt{high} & \scorebar{40.27}{BarGemini}{\textnormal} & 40.40 / 40.96 / 39.46 & 28.16M & 115.7 & 202.3 \\
    \vendoricon{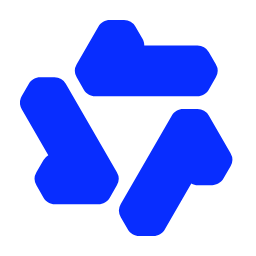}Qwen4-Max & Qoder CLI & \modVid & \texttt{xhigh} & \scorebar{26.25}{BarQwen}{\textnormal} & 24.15 / 26.18 / 28.41 & 23.28M & 137.8 & 167.5 \\
    \midrule
    \rowcolor{LinkSand}
    \multicolumn{9}{l}{\textbf{LLM Model Comparison} \textnormal{(fixed OpenCode)}} \\
    \midrule
    \vendoricon{openai}GPT-6.2 Sol & OpenCode & \modVis & \texttt{max} & \scorebar{45.55}{BarOpenAI3}{\textnormal} & 45.33 / 44.79 / 46.53 & 20.86M & 192.0 & 739.1 \\
    \vendoricon{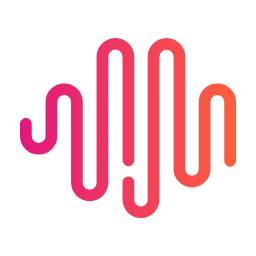}MiniMax M4 & OpenCode & \modVid & \texttt{max} & \scorebar{28.77}{BarMiniMax}{\textnormal} & 28.20 / 27.55 / 30.53 & 40.50M & 292.1 & 375.2 \\
    \vendoricon{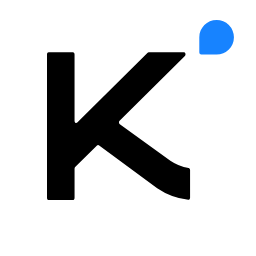}Kimi K3.1 Pro & OpenCode & \modVis & \texttt{max} & \scorebar{26.09}{BarKimi}{\textnormal} & 25.45 / 25.00 / 27.86 & 25.54M & 164.1 & 436.3 \\
    \vendoricon{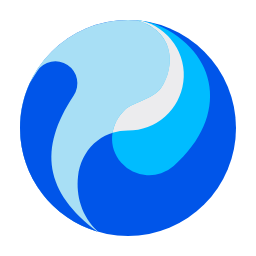}Hunyuan Hy4 & OpenCode & \modVis & \texttt{high} & \scorebar{25.95}{BarHunyuan}{\textnormal} & 26.67 / 25.50 / 25.68 & 23.45M & 235.9 & 253.5 \\
    \vendoricon{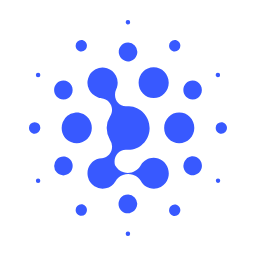}GLM-5.4 & OpenCode & \modVid & \texttt{max} & \scorebar{24.14}{BarZhipu}{\textnormal} & 23.18 / 24.32 / 24.92 & 22.25M & 230.6 & 258.1 \\
    \vendoricon{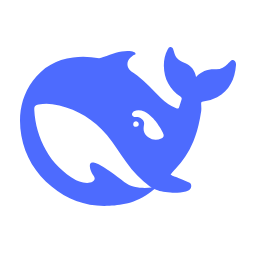}DeepSeek-V4.1-Flash & OpenCode & \modVis & \texttt{max} & \scorebar{23.84}{BarDeepSeek}{\textnormal} & 24.07 / 23.58 / 23.87 & 42.24M & 420.0 & 507.4 \\
    \vendoricon{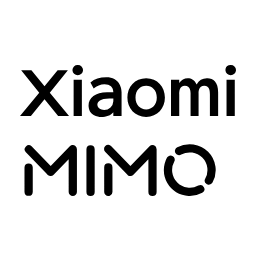}MiMo-V2.6-Pro & OpenCode & \modOmni & \texttt{enabled}$^*$ & \scorebar{20.34}{BarMiMo}{\textnormal} & 19.16 / 20.19 / 21.64 & 21.60M & 199.1 & 242.8 \\
    \vendoricon{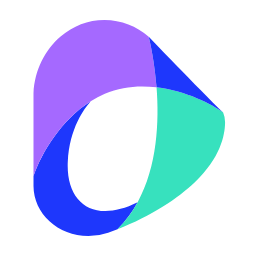}Doubao-Seed-2.1-Pro & OpenCode & \modVid & \texttt{high} & \scorebar{19.21}{BarDoubao}{\textnormal} & 18.04 / 20.24 / 19.34 & 31.84M & 312.4 & 353.4 \\
    \bottomrule
  \end{tabular}}
\end{table}

\Cref{tab:main_results} summarizes the results across three rounds. Appendix~\ref{app:heatmap} gives the full $88\times 17$ heatmap of scores by task and configuration. Three patterns emerge.

\textbf{(1)~A clear performance gap separates the top nine configurations from the rest.} Vision-only \textbf{Claude Opus~5.6} ranks first at \textbf{62.34}, ahead of omni-modal \textbf{GPT-6.3 Astra} (59.30). The top nine configurations span 40.27--62.34, separated by an \textbf{11.50-point gap} from the remaining eight configurations, all below 30 and led by MiniMax~M4 at 28.77. Even the top configuration leaves more than 37 points of headroom below the maximum, confirming that \benchname{} remains far from saturated.

\textbf{(2)~Mean scores are stable across rounds.} Across R1, R2, and R3, mean scores vary little for leading configurations: Claude Opus~5.6 shifts by less than 0.3 points, while GPT-6.2 Sol and GPT-6.2 Astra vary by roughly 1.2--1.4 points. The overall ranking is highly consistent across rounds. Appendices~\ref{app:diagnostics} and~\ref{app:pairwise} report the stability metrics and task-clustered bootstrap intervals.

\textbf{(3)~Execution efficiency and compute overhead diverge sharply from accuracy.} Higher token and interaction budgets do not reliably raise scores (\Cref{fig:domain_subset}b): high-churn OpenCode systems such as DeepSeek-V4.1-Flash and MiniMax~M4 consume more tokens per run than top-ranked Claude Opus~5.6 while scoring below 30, whereas Antigravity CLI and Codex anchor the token-accuracy Pareto frontier alongside Claude Opus~5.6. On the matched GPT-6.2 Sol backbone, OpenCode increases token use, doubles turns, and inflates tool calls nearly 8$\times$ over Codex for virtually the same accuracy. Compared with Agents' Last Exam~\citep{sun2026ale,ale2026leaderboard}, \benchname{} also incurs substantially higher compute, with leading configurations consuming 16.7--37.1M tokens per run and matched models requiring 2.1$\times$--8.4$\times$ the runtime (Appendix~\ref{app:cost}).

\subsection{Further Analysis}
\label{sec:further_analysis}

\begin{figure}[t]
  \centering
  \includegraphics[width=\textwidth]{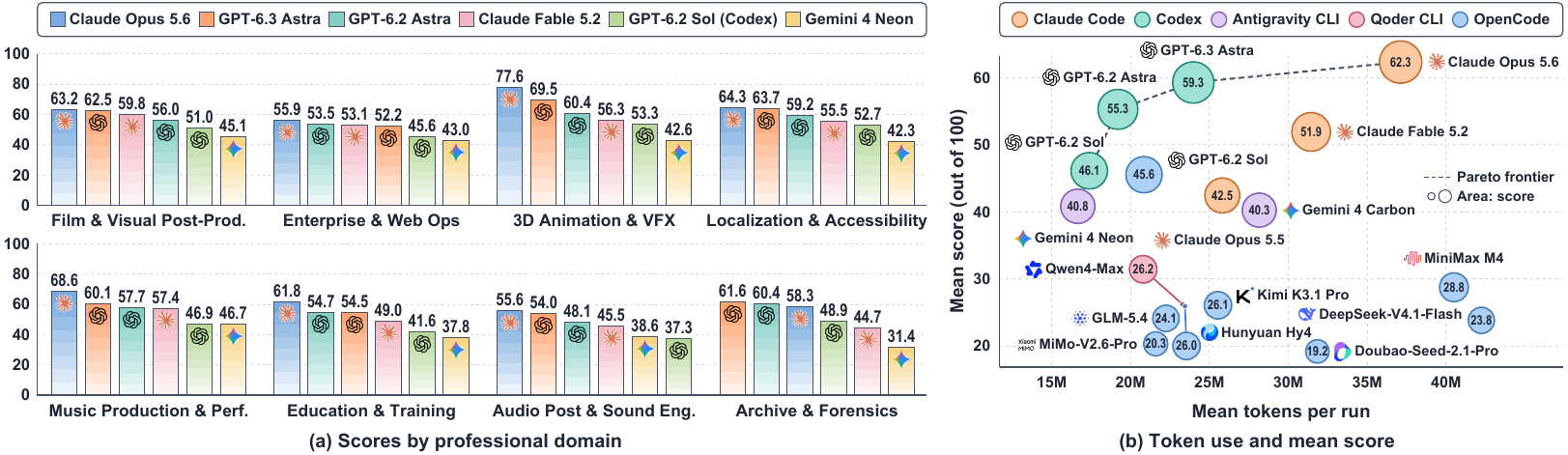}
  \caption{\textbf{Domain performance and token efficiency across \benchname{}.} \textbf{(a)}~Three-round mean scores across all \numdomains{} professional domains for six representative configurations, with domains ordered by decreasing \nummodels{}-configuration mean and bars sorted in descending order. \textbf{(b)}~Mean tokens per run versus three-round mean score across all \nummodels{} configurations, colored by harness with circle area proportional to score; the dashed curve traces the Pareto frontier. Domain counts and the complete $17\times 8$ matrix appear in Appendices~\ref{app:domains} and~\ref{app:matrix}.}
  \label{fig:domain_subset}
\end{figure}

\paragraph{Performance Across Domains and Toolchains.}
Mean scores vary widely across the \numdomains{} professional domains (\Cref{fig:domain_subset}a). Across all \nummodels{} configurations, mean scores are highest in \emph{Film \& Visual Post-Production} (43.78), \emph{Enterprise \& Web Ops} (43.06), and \emph{3D Animation \& VFX} (42.06), and lowest in \emph{Archive \& Forensics} (31.60) and \emph{Audio Post-Production \& Sound Engineering} (31.81). Claude Opus~5.6 leads in seven of the eight domains, with its widest margins over GPT-6.3 Astra in \emph{Music Production \& Performance} (68.64 vs.\ 60.14) and \emph{3D Animation \& VFX} (77.59 vs.\ 69.53), while also edging it in \emph{Film \& Visual Post-Production} (63.23 vs.\ 62.47). Omni-modal GPT-6.3 Astra leads \emph{Archive \& Forensics} (61.63) and records its largest gains over vision-only GPT-6.2 Astra in \emph{3D Animation \& VFX}, \emph{Film \& Visual Post-Production}, and \emph{Audio Post-Production}. Gemini~4 Neon ranks below GPT-6.2 Sol overall but outscores both GPT-6.2 Sol configurations in \emph{Audio Post-Production} and matches Codex-hosted GPT-6.2 Sol in \emph{Music Production} while outscoring OpenCode-hosted GPT-6.2 Sol. Scores are consistently higher on browser, Shotcut/MLT, and REAPER workflows than on Blender, FFmpeg signal processing, or MuseScore notation.

\begin{figure}[t]
  \centering
  \includegraphics[width=0.98\textwidth]{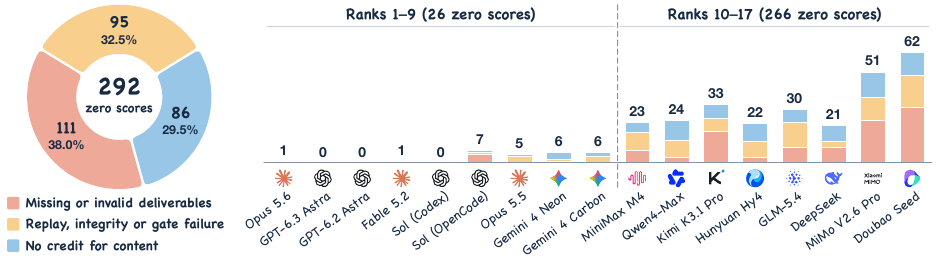}
  \caption{\textbf{Zero scores by cause and configuration.} The ring shows why 292 runs scored zero across three rounds. Bars give the counts for each configuration, ordered by mean score. The nine highest-scoring configurations account for 26 zero scores and the remaining eight for 266.}
  \label{fig:failure_scaling}
\end{figure}

\paragraph{Zero-Score Root Causes.}
\label{sec:failure_analysis}
Across all \nummodels{} configurations, 292 runs score zero, concentrated sharply below the performance gap: the top nine configurations incur only 26 zero scores, with all three Codex configurations recording none, compared with 266 across the remaining eight. Classifying all 292 zero scores into three mutually exclusive categories (\Cref{fig:failure_scaling}) shows that 111 (38.0\%) stem from missing or invalid deliverables, 95 (32.5\%) fail project replay, integrity, or task-specific hard gates, and 86 (29.5\%) pass all gates but earn no credit for technical accuracy. Thus, 206 of the 292 zero scores (70.5\%) stem from missing deliverables or failed integrity, replay, and hard gates, a share consistent across both tiers (73.1\% vs.\ 70.3\%).

\paragraph{Subagent Delegation Overhead.}
Thirteen of the \nummodels{} configurations spawn subagents in 332 runs, whereas all four OpenAI configurations never delegate even under OpenCode and Claude Opus~5.6 delegates in only 6 runs (2.3\%). Across 160 within-task paired comparisons matching the same configuration with and without delegation (\Cref{tab:subagent_overhead}), subagent spawning multiplies mean token usage by 2.47$\times$ and runtime by 1.26$\times$ for only +1.37 points (Wilcoxon $p=0.019$). Among the three heaviest delegators, delegating runs consume 44.9--52.3\% of total tokens yet yield negligible or negative paired returns (individual $p>0.41$, pooled $p=0.924$), indicating that unstructured delegation acts largely as a compute multiplier.

\begin{table}[t]
  \centering
  \captionsetup{skip=4.5pt,font=omnicomp,justification=raggedright,singlelinecheck=false}
  \caption{\textbf{Subagent delegation footprint and within-task paired returns.} We list the five most frequent delegators and the pooled 13-configuration total. \textbf{Runs}: delegating runs and share of all runs. \textbf{Tok Share}: share of total tokens in delegating runs. \textbf{Paired $n$}: matched same-model, same-task pairs with and without delegation. \textbf{Tok Ratio} and \textbf{$\Delta$ Score}: mean paired token multiplier and score delta (delegating minus single-agent). \textbf{W / T / L}: delegating paired wins, ties, and losses.}
  \label{tab:subagent_overhead}
  \scriptsize
  \setlength{\tabcolsep}{4.6pt}
  \renewcommand{\arraystretch}{1.16}
  \resizebox{\textwidth}{!}{%
  \begin{tabular}{l l r r r r r c}
    \toprule
    \rowcolor{LinkPanel}
    \textbf{Configuration} & \textbf{Harness} & \textbf{Runs (\%)} & \textbf{Tok Share} & \textbf{Paired $n$} & \textbf{Tok Ratio} & \textbf{$\Delta$ Score} & \textbf{W / T / L} \\
    \midrule
    MiniMax M4 & OpenCode & 79 (29.9\%) & 51.3\% & 32 & 2.07$\times$ & +1.59 & 17 / 2 / 13 \\
    Claude Fable 5.2 & Claude Code & 62 (23.5\%) & 44.9\% & 19 & 1.82$\times$ & $-$0.66 & 9 / 0 / 10 \\
    Kimi K3.1 Pro & OpenCode & 58 (22.0\%) & 52.3\% & 36 & 2.51$\times$ & $-$1.84 & 19 / 2 / 15 \\
    Claude Opus 5.5 & Claude Code & 38 (14.4\%) & 27.6\% & 16 & 2.52$\times$ & +1.41 & 11 / 0 / 5 \\
    MiMo-V2.6-Pro & OpenCode & 34 (12.9\%) & 29.0\% & 19 & 3.62$\times$ & +1.88 & 12 / 1 / 6 \\
    \midrule
    \rowcolor{LinkLavender}
    \textbf{All Delegating (13 configs)} & \textbf{Mixed} & \textbf{332 (9.7\%)} & \textbf{20.7\%} & \textbf{160} & \textbf{2.47$\times$} & \textbf{+1.37} & \textbf{93 / 9 / 58} \\
    \bottomrule
  \end{tabular}}
\end{table}

\paragraph{Trajectory Compliance Audit.}
The task brief and runtime specification allow agents to consult documentation but prohibit searches for source datasets, original transcripts, audio stems, or reference solutions. We invalidate any run with a confirmed violation and repeat it from scratch. Automated screening and manual review of 4,488 trajectories ($17 \times 88 \times 3$) across all \nummodels{} configurations identify \textbf{9 trajectories with prohibited queries (0.20\%)}. Seven involve DeepSeek-V4.1-Flash, one involves GLM-5.4, and one involves Doubao-Seed-2.1-Pro. For example, one flagged run requests an external English subtitle file for the source film. Fourteen configurations record \textbf{no confirmed violations} (Appendix~\ref{app:compliance}).

\subsection{Error Analysis}
We use model-assisted annotation to identify the main source of error in each trajectory. We compare the agent's actions and tool outputs with the task requirements and evaluation feedback. When several issues arise, we select the one whose correction would most improve the result.
\par\noindent
\textbf{(1) Perception \& Understanding.} The agent misinterprets the task or misidentifies objects, actions, sounds, or their relationships in the source material.\\
\textbf{(2) Planning \& Strategy.} The agent understands the goal but chooses an unsuitable method, relies on an unsupported assumption, or plans steps in the wrong order.\\
\textbf{(3) Implementation \& Execution.} The agent follows a viable plan but makes errors in code, calculations, editing, parameter settings, or tool use.\\
\textbf{(4) Verification \& Delivery.} The agent overlooks a correctable defect during review, leaves a known issue unresolved, omits required files, or exports the wrong version.

\begin{figure}[t]
  \centering
  \includegraphics[width=\linewidth]{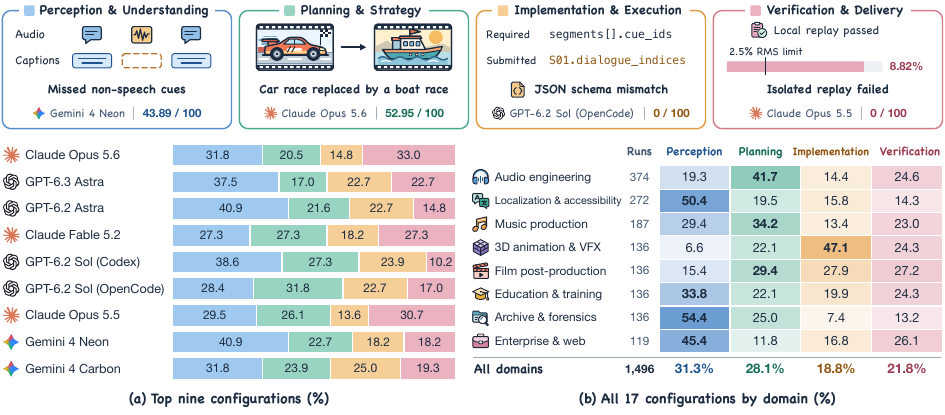}
  \caption{\textbf{Primary error attribution across \benchname{}.} The top row shows four representative failure cases covering each error category, drawn from Round~1 for perception and Round~2 for the remaining three categories. The bottom panels report Round~1 distributions: \textbf{(a)}~error shares for the top nine configurations ordered by three-round mean score across 88 tasks each, and \textbf{(b)}~error shares within each domain across all \nummodels{} configurations and 1,496 runs, with bold marking the largest share in each row.}
  \label{fig:error-attribution}
\end{figure}

Across all 1,496 Round~1 runs, perception and understanding form the largest primary error source at 31.3\%, followed by planning at 28.1\%, verification at 21.8\%, and implementation at 18.8\%.
Dominant failures shift sharply with capability and harness: the top nine configurations are led by perception, whereas the remaining eight flip to planning.
Among leading systems (\Cref{fig:error-attribution}a), GPT-6.2 Astra, Gemini~4 Neon, GPT-6.3 Astra, and Codex-hosted GPT-6.2 Sol remain perception-led, whereas Claude Opus~5.6 and Opus~5.5 peak in verification and delivery, and GPT-6.2 Sol shifts from perception-led on Codex to planning-led on OpenCode.

Error profiles also separate cleanly by domain (\Cref{fig:error-attribution}b).
Perception dominates information-heavy domains including \emph{Archive \& Forensics}, \emph{Localization \& Accessibility}, \emph{Enterprise \& Web Ops}, and \emph{Education \& Training}; for example, Gemini~4 Neon recovers nearly all spoken dialogue in bilingual SDH subtitling yet misses most non-speech sound cues.
Planning leads \emph{Audio Post-Production}, \emph{Music Production}, and \emph{Film Post-Production}, as when Claude Opus~5.6 replaces a car race with unrelated boat-race footage.
By contrast, \emph{3D Animation \& VFX} is dominated by implementation and execution, while contract and replay failures appear across domains, from JSON schema mismatches in GPT-6.2 Sol to isolated REAPER re-rendering failures in Claude Opus~5.5 after local checks pass.

\section{Conclusion}
\label{sec:conclusion}

We present \textbf{\benchfull{} (\benchname{})}, shifting omni-modal agent evaluation from passive perception to long-horizon, verifiable media production across \numdomains{} professional domains.
Evaluating \nummodels{} model--harness configurations over three rounds reveals a wide gap to production-grade reliability: even the strongest agent configuration falls short of studio standards, while many systems collapse at contract, packaging, and project-replay gates before content assessment.
Closing this gap requires progress on three fronts: causal project-to-render discipline across multi-application toolchains; fine-grained non-speech, music, and temporal perception beyond transcript- or spectrogram-driven pipelines; and independent closed-loop cross-modal self-verification over rendered outputs rather than self-referential checks or ungrounded tool churn.
By releasing \benchname{}'s open workflows, unified runtime, and host-side verifiers, we establish a rigorous foundation for autonomous, verifiable audio-visual agents.

\bibliographystyle{assets/plainnat}
\bibliography{references}

\clearpage
\appendix

\definecolor{PillPassFG}{HTML}{166534}
\definecolor{PillPassBG}{HTML}{DCFCE7}
\definecolor{PillPartialFG}{HTML}{92400E}
\definecolor{PillPartialBG}{HTML}{FEF3C7}
\definecolor{PillFailFG}{HTML}{991B1B}
\definecolor{PillFailBG}{HTML}{FEE2E2}
\definecolor{CardMetaBG}{HTML}{F6F4FB}
\definecolor{CardSubHead}{HTML}{4A3B7A}

\newcommand{\cardpill}[3]{%
  \tikz[baseline=(p.base)]{%
    \node[
      rounded corners=2.2pt,
      fill=#2,
      draw=#3!45,
      line width=0.5pt,
      text=#3,
      inner xsep=5pt,
      inner ysep=1.7pt,
      font=\fontsize{7.2}{8}\selectfont\sffamily\bfseries
    ] (p) {#1};%
  }%
}
\newcommand{\pillpass}{\cardpill{PASS}{PillPassBG}{PillPassFG}}
\newcommand{\pillpartial}{\cardpill{PARTIAL}{PillPartialBG}{PillPartialFG}}
\newcommand{\pillfail}{\cardpill{FAIL}{PillFailBG}{PillFailFG}}

\newtcolorbox{taskcardbox}[2][]{%
  enhanced,
  breakable=false,
  colback=white,
  colframe=LinkPurple!78,
  colbacktitle=LinkLavender,
  coltitle=LinkPurple,
  fonttitle=\sffamily\bfseries\fontsize{9.6}{11.4}\selectfont,
  title={#2},
  titlerule=0.6pt,
  titlerule style={LinkPurple!35},
  boxrule=0.75pt,
  arc=3.5pt,
  left=7pt,
  right=7pt,
  top=4.5pt,
  bottom=5pt,
  toptitle=4pt,
  bottomtitle=4pt,
  before skip=4pt,
  after skip=2pt,
  #1
}

\newcommand{\cardmetabar}[1]{%
  \begin{tcolorbox}[
    enhanced,
    colback=CardMetaBG,
    colframe=LinkPurple!22,
    boxrule=0.4pt,
    arc=2pt,
    left=5.5pt,
    right=5.5pt,
    top=2.8pt,
    bottom=2.8pt,
    before skip=0pt,
    after skip=4pt
  ]%
  \sffamily\fontsize{7.5}{9.6}\selectfont\color{LinkNavy}#1%
  \end{tcolorbox}%
}

\newcommand{\cardgridhead}[1]{%
  {\sffamily\bfseries\fontsize{7.1}{8.5}\selectfont\color{CardSubHead}\MakeUppercase{#1}}\par\vspace{1.8pt}%
}

\newcommand{\carditem}[1]{%
  \noindent\hangindent=0.75em\hangafter=1{\color{LinkPurple}\textbullet}\hspace{0.35em}#1\par\vspace{1.2pt}%
}

\newtcolorbox{verifierformula}[1][]{%
  enhanced,
  colback=LinkPanel!75,
  colframe=LinkPurple!40,
  boxrule=0.5pt,
  arc=2pt,
  left=7pt,
  right=7pt,
  top=4pt,
  bottom=4pt,
  before skip=4pt,
  after skip=5pt,
  fontupper=\footnotesize,
  #1
}


\phantomsection
\addcontentsline{toc}{section}{Appendix Contents}
\begingroup
  \makeatletter
  \setcounter{tocdepth}{3}
  \setlength{\parskip}{0pt}
  \sffamily\fontsize{10}{15.4}\selectfont
  \hypersetup{linkcolor=LinkNavy,linktoc=all}
  \renewcommand*\l@section[2]{%
    \addvspace{7pt}%
    {\color{LinkPurple}\bfseries\fontsize{11}{17}\selectfont
     \@dottedtocline{1}{0em}{2.3em}{#1}{#2}}}
  \renewcommand*\l@subsection{\@dottedtocline{2}{2.55em}{3.0em}}
  \renewcommand*\l@subsubsection[2]{%
    {\small\@dottedtocline{3}{6.0em}{3.65em}{#1}{#2}}}
  \makeatother
  \appendixcontents
\endgroup
\clearpage
\startappendixentries
\setcounter{secnumdepth}{3}

\makeatletter
\newcommand{\appcardheading}[2]{%
  \refstepcounter{subsubsection}%
  \def\@currentlabelname{#2}%
  \label{#1}%
  \addcontentsline{toc}{subsubsection}{\protect\numberline{\thesubsubsection}#2}}
\makeatother

\section{Benchmark Construction and Task Inventory}
\label{app:tasks}

\subsection{Task Selection and Quality Control}
\label{app:curation}

We select tasks that require both audio and visual evidence and produce outputs that can be verified independently. We annotate all tasks and subsequently review every annotation against the source media. We also run reference solutions in the evaluation container and test whether the verifiers reject submissions that are empty or omit one modality (\Cref{sec:construction}). Before each run, the host verifies every file in \code{/workspace/materials} against its SHA-256 manifest entry.

We independently constructed 79 of the \numtasks{} tasks (89.8\%) as end-to-end production workflows from raw media or underlying perception datasets, including multi-camera kitchen recordings from CMU-MMAC~\citep{delatorre2009mmac}.\footnote{The kitchen-recording data used in this paper was obtained from kitchen.cs.cmu.edu and the data collection was funded in part by the National Science Foundation under Grant No. EEEC-0540865.} The remaining nine tasks (10.2\%) build on public benchmarks across three tiers: four tasks (4.5\%) reconstruct multimodal perception QA suites into end-to-end interactive production briefs---one from MuSP-Bench~\citep{dujardin2026musp}, one combining MuSP-Bench with HumMusQA~\citep{weck2026hummusqa}, and two from OmniEchoBench~\citep{liu2026omniecho}---requiring agents to build interactive score-to-performance websites or multichannel acoustic forensic reports; three tasks (3.4\%) extend visual agent benchmarks into cross-modal audio-visual workflows---two from VibePrevisBench~\citep{chen2026vibeprevisbench} and one from FrontierVideo~\citep{team2026frontiervideo}---by adding field-audio retrieval, Foley sound design, and editable soundtrack synchronization to silent 3D previsualization and motion tasks; and two tasks (2.3\%) serve as external benchmark anchors from Omni2Web~\citep{han2026omni2web} and AVCodeEdit~\citep{chen2026avcodeedit}, retaining the original task objectives under our unified GPU container and host-side three-layer verification protocol.

\subsection{Task Distribution and Media Statistics}
\label{app:domains}

The \numtasks{} tasks span \numdomains{} domains and use 2,140 staged input entries. Of these tasks, 23 enable an on-demand virtual desktop alongside the command-line workspace. Across deliverables, 54 tasks require rendered media, 22 require editable projects, and 13 require native projects for two different applications. \Cref{tab:domain_summary} reports task counts and three-round mean scores by domain.

\begin{table}[H]
  \centering
  \captionsetup{skip=3.5pt,font=omnicomp,justification=raggedright,singlelinecheck=false}
  \caption{\textbf{Domain-level breakdown of \benchname{} (\numtasks{} tasks) and three-round means across \nummodels{} model--harness configurations.} All \numtasks{} tasks are scheduled across three rounds, and 23 tasks enable an on-demand virtual desktop. The overall mean of 37.68 averages all 4,447 scored runs across the \nummodels{} configurations.}
  \label{tab:domain_summary}
  \footnotesize
  \setlength{\tabcolsep}{4.0pt}
  \renewcommand{\arraystretch}{1.04}
  \begin{tabularx}{\textwidth}{l c c c Y}
    \toprule
    \rowcolor{LinkPanel}
    \textbf{Professional Domain} & \textbf{Tasks} & \textbf{\shortstack{Desktop\\Enabled}} & \textbf{3-Rd Mean} & \textbf{Representative Workflows \& Deliverables} \\
    \midrule
    Audio Post \& Sound Eng. & 22 & 10 & 31.81 & Layered Foley (\texttt{.rpp}), drum repair, spatial soundscape bench~\citep{shimada2023starss23}, multi-track dialogue, stem separation \\
    Localization \& Accessibility & 16 & 0 & 40.87 & Dialect/SDH subtitles, bilingual Mandarin dubbing, sign-language dubbing, audio description, privacy redaction \\
    Music Production \& Perf. & 11 & 2 & 40.68 & Measure-level piano critique, vocal-to-MV arrangement, chamber concert QC, score study sites, film scoring \\
    3D Animation \& VFX & 8 & 6 & 42.06 & Multi-shot 3D previs synced to location audio (\texttt{.blend}), 3D dialogue/rigging animation, Rubik's Cube AV sync \\
    Film \& Visual Post-Prod. & 8 & 0 & 43.78 & Script-to-footage commentary editing, chroma keying, low-light/animated restoration, brand ident animation \\
    Education \& Training & 8 & 2 & 34.05 & Piano transcription \& 3D fingering, bird field guide, cooking error review, badminton \& esports dashboards \\
    Archive \& Forensics & 8 & 0 & 31.60 & Async 3-camera acoustic forensics, camera-trap audits, video-wall tracing, long-film captioning, bughouse chess \\
    Enterprise \& Web Ops & 7 & 3 & 43.06 & Dual-camera assembly ledgers, illustrated craft/assembly manuals, meeting briefs, screencast web editing \\
    \midrule
    \rowcolor{LinkLavender}
    \textbf{Total} & \textbf{\numtasks{}} & \textbf{23} & \textbf{37.68} & \textbf{2,140 staged input entries; 5h GPU budget} \\
    \bottomrule
  \end{tabularx}
\end{table}

\clearpage
\subsection{Complete Task Inventory}
\label{app:inventory}
\Cref{tab:inventory_part1,tab:inventory_part2} list all \numtasks{} tasks across the \numdomains{} domains with desktop availability, key software toolchains, required deliverables, and three-round mean and maximum scores.
\begin{table}[H]
  \centering
  \captionsetup{skip=3.5pt,font=omnicomp,justification=raggedright,singlelinecheck=false}
  \caption{\textbf{Complete \numtasks{}-task \benchname{} inventory --- Part 1 of 2, covering 49 tasks across Domains 1--3.} \textbf{Domain}: Audio = Audio Post \& Sound Eng., Local.\ = Localization \& Accessibility, Music = Music Production \& Perf. \textbf{Desktop Enabled}: whether the task enables an on-demand virtual desktop (\texttt{Yes}) or runs solely in the terminal (\texttt{No}). \textbf{Mean / Max}: mean score and highest single-run score for each task across \nummodels{} configurations and three rounds.}
  \label{tab:inventory_part1}
  \fontsize{7.1}{8.5}\selectfont
  \setlength{\tabcolsep}{3.0pt}
  \renewcommand{\arraystretch}{1.24}
  \begin{tabularx}{\textwidth}{>{\raggedright\arraybackslash}p{4.65cm} l c l Y r r}
    \toprule
    \rowcolor{LinkPanel}
    \textbf{Task ID} & \textbf{Dom.} & \textbf{\shortstack{Desktop\\Enabled}} & \textbf{Key Software} & \textbf{Deliverables} & \textbf{Mean} & \textbf{Max} \\
    \midrule
    \texttt{action\_\allowbreak{}scene\_\allowbreak{}foley} & Audio & Yes & REAPER, Shotcut & .rpp, .mlt, .mp4, 5 stems, JSON & 34.7 & 66.0 \\
    \texttt{adr\_\allowbreak{}take\_\allowbreak{}selection} & Audio & Yes & REAPER, Shotcut & .rpp, .mlt, .mp4, role WAVs, JSON & 51.3 & 75.3 \\
    \texttt{concert\_\allowbreak{}four\_\allowbreak{}stem\_\allowbreak{}separation} & Audio & No & FFmpeg/Py & 4 stem .mp4 (V/AG/EG/Cym) & 9.1 & 18.9 \\
    \texttt{concert\_\allowbreak{}lead\_\allowbreak{}vocal\_\allowbreak{}extraction} & Audio & No & FFmpeg/Py & lead\_vocal.mp4 & 22.1 & 26.1 \\
    \texttt{drum\_\allowbreak{}performance\_\allowbreak{}audio\_\allowbreak{}repair} & Audio & Yes & REAPER & .rpp, repaired .mp4/.wav, JSON & 35.2 & 95.0 \\
    \texttt{film\_\allowbreak{}dialogue\_\allowbreak{}reconstruction} & Audio & Yes & REAPER, Shotcut & .rpp, .mlt, .mp4, mix.wav, JSON & 51.3 & 79.1 \\
    \texttt{forgive\_\allowbreak{}reaper\_\allowbreak{}mix\_\allowbreak{}reconstruction} & Audio & No & REAPER & .rpp, mix.wav, 16 stems, JSON & 35.0 & 87.0 \\
    \texttt{guitar\_\allowbreak{}masked\_\allowbreak{}note\_\allowbreak{}recovery} & Audio & No & FFmpeg/Py & reconstructed\_notes.json & 28.8 & 93.8 \\
    \texttt{kitchen\_\allowbreak{}utensil\_\allowbreak{}sound\_\allowbreak{}detection} & Audio & No & FFmpeg/Py & detect.py, JSON/JSONL, clips & 6.1 & 14.3 \\
    \texttt{multichannel\_\allowbreak{}acoustic\_\allowbreak{}evidence} & Audio & No & Web & report.html, findings/evid.\ JSON & 28.8 & 51.7 \\
    \texttt{multichannel\_\allowbreak{}speaker\_\allowbreak{}isolation} & Audio & Yes & REAPER & .rpp, target/res.\ WAVs, .mp4, MD & 21.3 & 39.1 \\
    \texttt{nature\_\allowbreak{}scene\_\allowbreak{}foley} & Audio & Yes & REAPER, Shotcut & .rpp, .mlt, .mp4, 5 stems, JSON & 31.3 & 65.5 \\
    \texttt{object\_\allowbreak{}sound\_\allowbreak{}event\_\allowbreak{}detection} & Audio & No & FFmpeg/Py & detect.py, JSON/JSONL, MD & 2.1 & 8.3 \\
    \texttt{panoramic\_\allowbreak{}soundscape\_\allowbreak{}workbench} & Audio & Yes & Web & index.html, events/rev.\ JSON, MD & 54.3 & 80.3 \\
    \texttt{quintet\_\allowbreak{}score\_\allowbreak{}reconstruction} & Audio & No & MuseScore, PDF/Docs & notes.csv, 5 MusicXML, 5 PDFs & 49.8 & 91.2 \\
    \texttt{shines\_\allowbreak{}mix\_\allowbreak{}and\_\allowbreak{}score\_\allowbreak{}matching} & Audio & No & REAPER & .rpp, mix.wav, 42 stems, JSON & 34.1 & 69.0 \\
    \texttt{spatial\_\allowbreak{}audio\_\allowbreak{}annotation\_\allowbreak{}player} & Audio & Yes & Web & index.html, events/rev.\ JSON, MD & 40.2 & 79.2 \\
    \texttt{spatial\_\allowbreak{}audio\_\allowbreak{}forensics} & Audio & No & Web & report.html, findings/evid.\ JSON & 42.8 & 88.9 \\
    \texttt{string\_\allowbreak{}trio\_\allowbreak{}part\_\allowbreak{}remixing} & Audio & No & FFmpeg/Py & 3 remixed .mp4 videos & 22.1 & 78.2 \\
    \texttt{target\_\allowbreak{}speaker\_\allowbreak{}extraction} & Audio & Yes & REAPER & .rpp, target/res.\ WAVs, .mp4, MD & 21.5 & 40.8 \\
    \texttt{valkaama\_\allowbreak{}dialogue\_\allowbreak{}assembly} & Audio & Yes & REAPER, Shotcut & .rpp, .mlt, .mp4, role WAVs, JSON & 69.0 & 97.2 \\
    \texttt{woodwind\_\allowbreak{}trio\_\allowbreak{}part\_\allowbreak{}remixing} & Audio & No & FFmpeg/Py & 3 remixed .mp4 videos & 14.2 & 58.0 \\
    \midrule
    \texttt{animation\_\allowbreak{}audio\_\allowbreak{}description} & Local. & No & Web & .mp4, 4 WAVs, .vtt, HTML, JSON & 64.0 & 100.0 \\
    \texttt{bilingual\_\allowbreak{}sdh\_\allowbreak{}film\_\allowbreak{}subtitling} & Local. & No & FFmpeg/Py & 2 SDH .srt, manifest.json & 35.0 & 62.2 \\
    \texttt{card\_\allowbreak{}trick\_\allowbreak{}audio\_\allowbreak{}description} & Local. & No & Web & .mp4, 4 WAVs, .vtt, HTML, JSON & 62.3 & 98.3 \\
    \texttt{community\_\allowbreak{}sign\_\allowbreak{}language\_\allowbreak{}dubbing} & Local. & No & FFmpeg/Py & dubbed.mkv, reply.wav, JSON & 19.0 & 42.5 \\
    \texttt{dialect\_\allowbreak{}story\_\allowbreak{}subtitling} & Local. & No & FFmpeg/Py & repaired .mkv, .ass, 2 JSONs & 31.5 & 72.7 \\
    \texttt{dual\_\allowbreak{}mix\_\allowbreak{}mandarin\_\allowbreak{}dubbing} & Local. & No & FFmpeg/Py & dub .mp4, 3 WAVs, .srt/.ass & 59.8 & 80.9 \\
    \texttt{egocentric\_\allowbreak{}meeting\_\allowbreak{}subtitles} & Local. & No & FFmpeg/Py & preview.mp4, .ass/.srt, 2 JSONs & 54.8 & 82.5 \\
    \texttt{mandarin\_\allowbreak{}dub\_\allowbreak{}lip\_\allowbreak{}sync\_\allowbreak{}review} & Local. & No & FFmpeg/Py & answers.json, report.md & 40.8 & 75.8 \\
    \texttt{narrative\_\allowbreak{}sdh\_\allowbreak{}sound\_\allowbreak{}captioning} & Local. & No & FFmpeg/Py & 2 SDH .srt, manifest.json & 11.2 & 34.9 \\
    \texttt{newsroom\_\allowbreak{}footage\_\allowbreak{}privacy\_\allowbreak{}redaction} & Local. & No & FFmpeg/Py & redact.py, redacted .mp4, JSON & 16.2 & 63.2 \\
    \texttt{overlapping\_\allowbreak{}meeting\_\allowbreak{}subtitles} & Local. & No & FFmpeg/Py & preview.mp4, .ass/.srt, 2 JSONs & 52.5 & 86.2 \\
    \texttt{regional\_\allowbreak{}folktale\_\allowbreak{}localization} & Local. & No & FFmpeg/Py & repaired .mkv, .ass, 2 JSONs & 21.5 & 53.5 \\
    \texttt{school\_\allowbreak{}and\_\allowbreak{}service\_\allowbreak{}sign\_\allowbreak{}dubbing} & Local. & No & FFmpeg/Py & dubbed.mkv, reply.wav, JSON & 20.8 & 68.3 \\
    \texttt{selective\_\allowbreak{}av\_\allowbreak{}privacy\_\allowbreak{}redaction} & Local. & No & FFmpeg/Py & redact.py, redacted .mp4, JSON & 45.5 & 87.3 \\
    \texttt{swedish\_\allowbreak{}film\_\allowbreak{}localization} & Local. & No & FFmpeg/Py & dub .mp4, 3 WAVs, .srt/.ass & 51.5 & 66.7 \\
    \texttt{visual\_\allowbreak{}speech\_\allowbreak{}dub\_\allowbreak{}verification} & Local. & No & FFmpeg/Py & answers.json, report.md & 65.4 & 100.0 \\
    \midrule
    \texttt{code\_\allowbreak{}driven\_\allowbreak{}vocal\_\allowbreak{}music\_\allowbreak{}video} & Music & No & FluidSynth & mv.mp4, accomp./mix WAV, JSON & 50.0 & 65.5 \\
    \texttt{lazy\_\allowbreak{}song\_\allowbreak{}music\_\allowbreak{}video\_\allowbreak{}qc} & Music & No & FFmpeg/Py & review.json, report.md & 33.8 & 78.5 \\
    \texttt{listening\_\allowbreak{}and\_\allowbreak{}score\_\allowbreak{}study\_\allowbreak{}guide} & Music & No & Web & site/index.html, 2 JSONs, MD & 51.2 & 80.0 \\
    \texttt{locked\_\allowbreak{}picture\_\allowbreak{}music\_\allowbreak{}editing} & Music & Yes & REAPER & .rpp, film.mp4, mix.wav, JSON & 33.0 & 59.5 \\
    \texttt{mixed\_\allowbreak{}ensemble\_\allowbreak{}concert\_\allowbreak{}qc} & Music & No & FFmpeg/Py & players.json, forensics.json & 18.1 & 94.1 \\
    \texttt{piano\_\allowbreak{}performance\_\allowbreak{}feedback} & Music & No & FFmpeg/Py & feedback/followup JSON, WAVs, MD & 59.5 & 94.8 \\
    \texttt{piano\_\allowbreak{}score\_\allowbreak{}study\_\allowbreak{}site} & Music & No & Web & index.html, 2 JSONs, MD & 58.4 & 84.5 \\
    \texttt{singing\_\allowbreak{}voice\_\allowbreak{}reconstruction} & Music & Yes & REAPER, Shotcut & .rpp, .mlt, Final.mp4, WAVs, JSON & 38.2 & 54.0 \\
    \texttt{string\_\allowbreak{}quartet\_\allowbreak{}performance\_\allowbreak{}qc} & Music & No & FFmpeg/Py & players.json, forensics.json & 28.3 & 96.4 \\
    \texttt{uptown\_\allowbreak{}funk\_\allowbreak{}music\_\allowbreak{}video\_\allowbreak{}qc} & Music & No & FFmpeg/Py & review.json, report.md & 21.3 & 54.5 \\
    \texttt{vocal\_\allowbreak{}arrangement\_\allowbreak{}and\_\allowbreak{}music\_\allowbreak{}video} & Music & No & FluidSynth & mv.mp4, accomp./mix WAV, JSON & 55.6 & 71.4 \\
    \bottomrule
  \end{tabularx}
\end{table}

\clearpage
\begin{table}[p]
  \centering
  \captionsetup{skip=3.5pt,font=omnicomp,justification=raggedright,singlelinecheck=false}
  \caption{\textbf{Complete \numtasks{}-task \benchname{} inventory --- Part 2 of 2, covering 39 tasks across Domains 4--8.} \textbf{Domain}: 3D/VFX = 3D Animation \& VFX, Film = Film \& Visual Post-Prod., Educ.\ = Education \& Training, Forens.\ = Archive \& Forensics, Web/Ops = Enterprise \& Web Ops. \textbf{Key Software}: MS = MuseScore, FS = FluidSynth. Other columns follow \Cref{tab:inventory_part1}.}
  \label{tab:inventory_part2}
  \fontsize{7.1}{8.5}\selectfont
  \setlength{\tabcolsep}{3.0pt}
  \renewcommand{\arraystretch}{1.55}
  \begin{tabularx}{\textwidth}{>{\raggedright\arraybackslash}p{4.65cm} l c l Y r r}
    \toprule
    \rowcolor{LinkPanel}
    \textbf{Task ID} & \textbf{Dom.} & \textbf{\shortstack{Desktop\\Enabled}} & \textbf{Key Software} & \textbf{Deliverables} & \textbf{Mean} & \textbf{Max} \\
    \midrule
    \texttt{character\_\allowbreak{}rigging\_\allowbreak{}and\_\allowbreak{}animation} & 3D/VFX & Yes & Blender & scene.blend, film.mp4, notes.md & 50.5 & 90.5 \\
    \texttt{ensemble\_\allowbreak{}dialogue\_\allowbreak{}animation} & 3D/VFX & Yes & Blender, Shotcut & scene.blend, .mlt, .mp4, .srt, MD & 23.2 & 88.0 \\
    \texttt{evacuation\_\allowbreak{}previs\_\allowbreak{}sync} & 3D/VFX & No & Blender & solution.py, .blend, .mp4, JSON & 54.8 & 76.6 \\
    \texttt{group\_\allowbreak{}banter\_\allowbreak{}reconstruction} & 3D/VFX & Yes & Blender, Shotcut & scene.blend, .mlt, .mp4, .srt, MD & 23.7 & 96.0 \\
    \texttt{heavy\_\allowbreak{}mech\_\allowbreak{}animation\_\allowbreak{}and\_\allowbreak{}foley} & 3D/VFX & Yes & Blender, REAPER & scene.blend, .rpp, .mp4, delivery.json & 43.2 & 82.9 \\
    \texttt{multiview\_\allowbreak{}animation\_\allowbreak{}and\_\allowbreak{}foley} & 3D/VFX & Yes & Blender, REAPER & scene.blend, .rpp, .mp4, delivery.json & 49.2 & 69.4 \\
    \texttt{rubiks\_\allowbreak{}cube\_\allowbreak{}finger\_\allowbreak{}animation} & 3D/VFX & Yes & Blender, Shotcut & .blend, .mlt, .mp4, .wav, .srt, JSON & 31.4 & 94.4 \\
    \texttt{show\_\allowbreak{}jumping\_\allowbreak{}previs\_\allowbreak{}sync} & 3D/VFX & No & Blender & solution.py, .blend, .mp4, JSON & 57.9 & 75.3 \\
    \midrule
    \texttt{animated\_\allowbreak{}film\_\allowbreak{}av\_\allowbreak{}restoration} & Film & No & FFmpeg/Py & 2 .mkv, preview.mp4, .wav, JSONs & 46.3 & 73.0 \\
    \texttt{brand\_\allowbreak{}ident\_\allowbreak{}animation} & Film & No & FFmpeg/Py & 2 .mp4, render.py, 3 JSONs & 33.5 & 59.3 \\
    \texttt{chroma\_\allowbreak{}key\_\allowbreak{}and\_\allowbreak{}dialogue\_\allowbreak{}separation} & Film & No & FFmpeg/Py & 3 .mp4, 3 WAVs, 200 PNGs, JSON & 53.2 & 74.0 \\
    \texttt{low\_\allowbreak{}light\_\allowbreak{}performance\_\allowbreak{}restoration} & Film & No & FFmpeg/Py & 2 .mkv, preview.mp4, .wav, JSONs & 50.9 & 87.5 \\
    \texttt{mechanical\_\allowbreak{}animation\_\allowbreak{}and\_\allowbreak{}foley} & Film & No & Remotion & Remotion TSX, render.py, WAVs, JSON & 20.0 & 66.7 \\
    \texttt{race\_\allowbreak{}scene\_\allowbreak{}av\_\allowbreak{}editing} & Film & No & FFmpeg/Py & final.mp4, render.sh, code/MD & 59.6 & 99.6 \\
    \texttt{scarlet\_\allowbreak{}street\_\allowbreak{}paired\_\allowbreak{}shot\_\allowbreak{}editing} & Film & No & FFmpeg/Py & commentary.mp4, .srt, JSON, MD & 39.6 & 59.8 \\
    \texttt{trapped\_\allowbreak{}commentary\_\allowbreak{}editing} & Film & No & FFmpeg/Py & commentary.mp4, .srt, JSON, MD & 47.1 & 61.2 \\
    \midrule
    \texttt{badminton\_\allowbreak{}rally\_\allowbreak{}analysis} & Educ. & No & PDF/Docs & match\_report.pdf, audio\_events.json & 38.4 & 82.8 \\
    \texttt{bird\_\allowbreak{}identification\_\allowbreak{}field\_\allowbreak{}guide} & Educ. & No & FFmpeg/Py & guide .mp4, .wav, .srt, JSON & 57.8 & 100.0 \\
    \texttt{chordal\_\allowbreak{}piano\_\allowbreak{}animation} & Educ. & Yes & Blender, MS, FS, PDF & .blend, .mscz/.xml/.pdf, .mid, .mp4 & 14.3 & 32.1 \\
    \texttt{cooking\_\allowbreak{}error\_\allowbreak{}review\_\allowbreak{}video} & Educ. & No & FFmpeg/Py & training.mp4, .wav, 2 JSONs & 42.1 & 71.5 \\
    \texttt{doubles\_\allowbreak{}badminton\_\allowbreak{}match\_\allowbreak{}audit} & Educ. & No & PDF/Docs & match\_report.pdf, audio\_events.json & 38.4 & 84.4 \\
    \texttt{esports\_\allowbreak{}team\_\allowbreak{}replay\_\allowbreak{}dashboard} & Educ. & No & Web & dashboard-base.mp4, 2 JSONs & 29.7 & 70.0 \\
    \texttt{mid\_\allowbreak{}lane\_\allowbreak{}duel\_\allowbreak{}analysis} & Educ. & No & Web & dashboard-base.mp4, 2 JSONs & 40.9 & 68.5 \\
    \texttt{piano\_\allowbreak{}transcription\_\allowbreak{}and\_\allowbreak{}fingering} & Educ. & Yes & Blender, MS, FS, PDF & .blend, .mscz/.xml/.pdf, .mid, .mp4 & 16.9 & 56.3 \\
    \midrule
    \texttt{bughouse\_\allowbreak{}game\_\allowbreak{}reconstruction} & Forens. & No & FFmpeg/Py & game.bpgn & 37.0 & 94.1 \\
    \texttt{camera\_\allowbreak{}trap\_\allowbreak{}event\_\allowbreak{}audit} & Forens. & No & FFmpeg/Py & event\_audit/manifest/query JSONs & 38.5 & 74.7 \\
    \texttt{film\_\allowbreak{}scene\_\allowbreak{}retrieval\_\allowbreak{}and\_\allowbreak{}captioning} & Forens. & No & FFmpeg/Py & captions.json, report.md & 52.1 & 71.6 \\
    \texttt{joneses\_\allowbreak{}video\_\allowbreak{}wall\_\allowbreak{}tracing} & Forens. & No & FFmpeg/Py & submission\_video/audio.csv & 26.3 & 84.3 \\
    \texttt{offscreen\_\allowbreak{}multicam\_\allowbreak{}forensics} & Forens. & No & FFmpeg/Py & forensic\_reconstruction.json & 45.1 & 65.0 \\
    \texttt{overlord\_\allowbreak{}video\_\allowbreak{}wall\_\allowbreak{}tracing} & Forens. & No & FFmpeg/Py & submission\_video/audio.csv & 19.6 & 92.7 \\
    \texttt{training\_\allowbreak{}kitchen\_\allowbreak{}acoustic\_\allowbreak{}timeline} & Forens. & No & FFmpeg/Py & forensic\_reconstruction.json & 21.3 & 64.4 \\
    \texttt{waterhole\_\allowbreak{}camera\_\allowbreak{}trap\_\allowbreak{}audit} & Forens. & No & FFmpeg/Py & event\_audit/manifest/query JSONs & 12.8 & 39.8 \\
    \midrule
    \texttt{assembly\_\allowbreak{}action\_\allowbreak{}log} & Web/Ops & Yes & Web & report.html, actions.json & 34.0 & 54.3 \\
    \texttt{cart\_\allowbreak{}assembly\_\allowbreak{}manual} & Web/Ops & Yes & PDF/Docs & manual.pdf, manual.docx, JSON & 39.1 & 67.6 \\
    \texttt{crochet\_\allowbreak{}pattern\_\allowbreak{}guide} & Web/Ops & No & PDF/Docs & tutorial.pdf, 2 JSONs & 25.5 & 43.8 \\
    \texttt{design\_\allowbreak{}review\_\allowbreak{}brief\_\allowbreak{}editing} & Web/Ops & No & FFmpeg/Py & final.mp4, .wav, .srt, 4 JSONs & 32.4 & 57.8 \\
    \texttt{meeting\_\allowbreak{}brief\_\allowbreak{}editing} & Web/Ops & No & FFmpeg/Py & final.mp4, .wav, .srt, 4 JSONs & 58.7 & 71.0 \\
    \texttt{paracord\_\allowbreak{}tutorial\_\allowbreak{}illustration} & Web/Ops & No & PDF/Docs & tutorial.pdf, 2 JSONs & 45.6 & 57.4 \\
    \texttt{screencast\_\allowbreak{}guided\_\allowbreak{}web\_\allowbreak{}editing} & Web/Ops & Yes & Web & edited.html (+ local assets) & 66.2 & 93.1 \\
    \bottomrule
  \end{tabularx}
\end{table}
\FloatBarrier

\clearpage
\subsection{Representative Task Cards}
\label{app:cards}

Each card follows one run. We pair input frames with views reconstructed from media and tool logs. Reference images are labeled separately. The \# labels index entries in each archived execution log; turns count agent messages.\par\vspace{7pt}

\begingroup
\setlength{\parindent}{0pt}
\setlength{\parskip}{0pt}
\newcommand{\showtask}[6]{%
  \appcardheading{#1}{#2}%
  {\sffamily\bfseries\fontsize{12.3}{15}\selectfont
   \textcolor{LinkPurple}{\thesubsubsection}\hspace{8pt}\textcolor{LinkNavy}{#2}\par}%
  \vspace{4pt}%
  {\sffamily\fontsize{8.5}{10.8}\selectfont\color{LinkNavy!85}%
   #4\enspace\textperiodcentered\enspace #5\par}%
  \vspace{8pt}%
  \noindent\includegraphics[page=#6,width=\linewidth]{figures/domain_traces.pdf}\par
  \vspace{8pt}%
}
\newcommand{\cardtext}[2]{%
  {\fontsize{9.7}{12.35}\selectfont\color{LinkText}%
   {\sffamily\bfseries\color{LinkNavy}#1.}\enspace #2\par}\vspace{4pt}%
}

\showtask{app:card_wall}{Audiovisual Source Tracing Across Screens}%
  {overlord\_video\_wall\_tracing}{Archive \& Forensics}{Terminal only}{1}
\cardtext{Task}{Trace a two-minute $5\times5$ video-wall edit to eight silent films. Record sources, timings, tiles and transforms in \texttt{submission\_video.csv}, and link audio in \texttt{submission\_audio.csv}.}
\cardtext{Verification}{The verifier matched 13 of 330 video rows and six of 39 audio rows, pairing clips by source, tile sequence, transform and overlap before checking each audio link.}

\clearpage
\showtask{app:card_piano}{Piano Transcription and 3D Keystroke Animation}%
  {chordal\_piano\_animation}{Education \& Training}{Desktop enabled}{2}
\cardtext{Task}{Transcribe a piano recording in MuseScore, synthesize it with FluidSynth and animate both hands on an 88-key Blender keyboard. Deliver the editable score, scene, MIDI, audio, and tutorial video.}
\cardtext{Verification}{The plot shows penetration only. The agent also noted the left little finger hovering above a key at 14.08--14.33\,s. The verifier samples motion at 60\,fps and checks key presses against MIDI notes (\S\ref{app:verifier_piano}).}

\clearpage
\showtask{app:card_foley}{Foley Sound Design for an Action Scene}%
  {action\_scene\_foley}{Audio Post-Production \& Sound Engineering}{Desktop enabled}{3}
\cardtext{Task}{Create five Foley stems for a silent 90\,s scene while preserving every frame. Deliver 12 files (video, mix, five stems, REAPER and Shotcut projects, three JSONs) and \texttt{media/}.}
\cardtext{Verification}{The verifier replays the project, compares the summed stems with the mix and checks overlap against 53 annotated events. These differ from the 126 cues in the agent's own test; lowering the correlation cutoff from 0.10 to 0.05 at steps~\#140--141 reflects the agent relaxing its own internal self-check script rather than any change to the benchmark verifier. A judge reviews individual sounds and the full mix (\S\ref{app:verifier_foley}).}

\clearpage
\showtask{app:card_previs}{3D Previsualization and Location Audio Synchronization}%
  {evacuation\_previs\_sync}{3D Animation \& VFX}{Terminal only}{4}
\cardtext{Task}{Reconstruct five evacuation-drill shots in Blender and locate the matching 44.5\,s excerpt in a 210\,s field recording. Deliver the build script, editable scene, video, and sync report.}
\cardtext{Verification}{The agent compared the render with its own excerpt. The verifier checks the excerpt against the reference, replays the script and inspects the audio strip, geometry and motion. A judge reviews the silent render before consulting the brief and reference footage (\S\ref{app:verifier_previs}).}

\clearpage
\showtask{app:card_dubbing}{Mandarin Dubbing for Chinese Sign Language Videos}%
  {community\_sign\_language\_dubbing}{Localization \& Accessibility}{Terminal only}{5}
\cardtext{Task}{Dub 20 signed utterances in Mandarin. Each reply must convey the signed message in context and fit its assigned window. Preserve the original video stream and timestamps. Deliver the dubbed video, audio track and turn annotations.}
\cardtext{Verification}{The verifier checks waveform consistency, timing and spillover. A judge separately assesses intelligibility and meaning. In the first turn, the dub retained the birthday setting but omitted the addressee, time, negation and intent of the signed utterance.}

\clearpage
\showtask{app:card_lowlight}{Low-Light Performance Restoration}%
  {low\_light\_performance\_restoration}{Film \& Visual Post-Production}{Terminal only}{6}
\cardtext{Task}{Restore a 26\,s performance clip and stereo soundtrack while preserving lighting, hand motion, and protected intervals. Deliver picture and audio masters, a preview, and an adjustable repair layer.}
\cardtext{Verification}{The verifier runs the replay script in isolation at three strengths. At half strength, the largest deviation from the midpoint was half an RGB code value. The verifier also compares the preview with both masters and evaluates restoration quality separately.}

\clearpage
\showtask{app:card_cart}{Illustrated Cart Assembly and Troubleshooting Manual}%
  {cart\_assembly\_manual}{Enterprise \& Web Operations}{Desktop enabled}{7}
\cardtext{Task}{Use a remotely guided assembly video to answer ten questions in Chinese. Distinguish spoken instructions, visible attempts and completed actions. Deliver timestamped evidence, an editable illustrated manual, a matching PDF and source screenshots.}
\cardtext{Verification}{For question 8, the verifier matched all four required facts but none of the five reference time intervals. The dots mark the four reference frames above. The agent left the final installation unconfirmed because a hand obscured the joint.}

\clearpage
\showtask{app:card_concert}{Music Video Quality Control for The Lazy Song}%
  {lazy\_song\_music\_video\_qc}{Music Production \& Performance}{Terminal only}{8}
\cardtext{Task}{Review the music video for \emph{The Lazy Song} and its stereo soundtrack before release. Document reproducible defects in \texttt{review.json} and \texttt{report.md}. Give the time intervals, supporting evidence and a proposed fix for each defect. List uncertain observations separately.}
\cardtext{Verification}{The verifier pairs reported and reference defects one to one based on timing and the nature of the fault. It matched six of the seven reports. Check~04 gave the exact interval but left the cause unresolved. Stereo correlation drops alone do not identify pitch shifts in vocals and accompaniment.}
\endgroup

\clearpage
\section{Evaluation Environment and Agent Configurations}
\label{app:infra}

\subsection{Evaluation Container}
\label{app:container}

All runs use the same GPU container image, \envimage{}. We build it from \code{nvidia/cuda:12.8.0-cudnn-runtime-ubuntu22.04} with CUDA~12.8 and a fixed Ubuntu~22.04 APT snapshot (\code{20261115T000000Z}). The host mounts specialist model weights as read-only files for the non-root execution user (UID/GID~\texttt{10001}).

\subsection{Software Tools and Local Specialist Models}
\label{app:tools}

The image includes the production tools used across all \numtasks{} tasks. For audio and video processing, it provides the default FFmpeg~\texttt{4.4.2} alongside an isolated static FFmpeg~\texttt{7.1.1} build at \code{/opt/omniale/ffmpeg-7.1.1/bin/}, REAPER~\texttt{7.86} bundled with Surge~XT~\texttt{1.3.4} LV2/VST3 and the Calf, LSP, MDA, x42, and Zam LV2 audio plugins, Shotcut~\texttt{24.08.29} (\code{shotcut-melt}), and SoX~\texttt{14.4.2}. For 3D, music notation, document, and web workflows, it includes Blender~\texttt{5.2.2 LTS}, MuseScore~\texttt{3.2.3}, FluidSynth~\texttt{2.2.5} with General MIDI SoundFonts, LibreOffice~\texttt{7.3.7}, \code{poppler-utils}, MediaInfo, and Node.js~\texttt{v22.23.5}. A read-only installation of Google Chrome for Testing~\texttt{140.0.7339.16} at \code{/opt/omniale/media-browser/chrome} supports H.264 and AAC decoding, which the default Playwright Chromium build lacks. The host mounts a fixed version of each CLI harness as read-only, separately from the container image (Appendix~\ref{app:setup}). Only the host accesses the isolated evaluators and weights. Host cache \code{<host-eval-cache>/} stores \code{faster-whisper-small.en}, \code{larger_clap_music}, \code{audiobox-aesthetics}, \code{vit_base_patch16_dinov3.lvd1689m}, and \code{CAM++}.

\Cref{tab:model_manifest_full} lists the \numlocalmodels{} specialist models available through the read-only \texttt{/models} mount (\Cref{sec:environment}). Thirteen run in the default runtime (\texttt{base}) and eleven in the isolated PyTorch runtime (\texttt{torch}). All \numlocalmodels{} passed an install-time offline inference verification as UID~\texttt{10001} with networking disabled (\texttt{--network none}), confirming zero runtime reliance on remote weight downloads (ordinary container network access remains enabled during evaluation). \texttt{/models} excludes all general-purpose text, vision, audio, and omni-modal foundation models.

\begin{table}[htbp]
  \centering
  \captionsetup{skip=4pt,font=omnicomp,justification=raggedright,singlelinecheck=false}
  \caption{\textbf{Complete manifest of all \numlocalmodels{} read-only local specialist models mounted at \code{/models} in \envimage{}.} PyTorch and quantized ONNX deployments of CLAP-HTSAT are counted separately, while SyncNet~v2 and S3FD form a single audio-visual alignment entry. \textbf{Env.}: \texttt{base} = default Python runtime (13 models); \texttt{torch} = isolated PyTorch runtime (11 models). All weights are pinned by upstream revision and file-level SHA-256 digests.}
  \label{tab:model_manifest_full}
  \scriptsize
  \setlength{\tabcolsep}{4.0pt}
  \renewcommand{\arraystretch}{1.04}
  \begin{tabularx}{\textwidth}{l l l c Y}
    \toprule
    \rowcolor{LinkPanel}
    \textbf{Category} & \textbf{Model Entry} & \textbf{Format / Precision} & \textbf{Env.} & \textbf{Production Role} \\
    \midrule
    Speech \& Align (6)
      & Whisper-large-v3 & CTranslate2 (\texttt{int8\_float16}) & \texttt{base} & High-accuracy multilingual ASR and timestamps \\
      & Whisper-large-v3-turbo & CTranslate2 (\texttt{int8\_float16}) & \texttt{base} & High-speed multilingual ASR and timestamps \\
      & Whisper-small & CTranslate2 (\texttt{int8}) & \texttt{base} & Lightweight CPU / low-VRAM ASR fallback \\
      & SenseVoice-INT8 & ONNX (\texttt{INT8}, Sherpa) & \texttt{base} & ZH/EN/JA/KO/YUE speech ASR with emotion tags \\
      & Silero-VAD & ONNX (\texttt{FP32}) & \texttt{base} & Frame-level voice activity interval detection \\
      & Wav2Vec2 Base 960h & PyTorch (\texttt{safetensors}) & \texttt{torch} & English CTC acoustic features and forced alignment \\
    \midrule
    Music, Sep.\ \& Tag (8)
      & HTDemucs & PyTorch (\texttt{.th}) & \texttt{torch} & Four-stem music source separation (V/D/B/O) \\
      & Piano-CRNN & PyTorch + ONNX (\texttt{FP32}) & \texttt{base} & Polyphonic piano note and pedal transcription \\
      & Basic Pitch & ONNX (\texttt{FP32}) & \texttt{base} & Instrument-agnostic pitch and onset activation \\
      & SepFormer-WSJ03Mix & PyTorch (SpeechBrain) & \texttt{torch} & Three-speaker overlapping speech separation \\
      & CLAP-HTSAT (Torch) & PyTorch (\texttt{.bin}, HF) & \texttt{torch} & General audio--text semantic embeddings \\
      & CLAP-HTSAT (ONNX) & ONNX (\texttt{INT8}, Xenova) & \texttt{base} & Quantized CPU audio--text embeddings \\
      & CLAP-Music (Larger) & PyTorch (\texttt{.bin}, HF) & \texttt{torch} & Music-domain timbre and arrangement embeddings \\
      & AST (AudioSet) & PyTorch (\texttt{safetensors}) & \texttt{torch} & 527-class environmental sound event tagging \\
    \midrule
    Speaker \& Sync (2)
      & SyncNet~v2 (+ S3FD) & PyTorch (\texttt{.model}+\texttt{.pth}) & \texttt{torch} & Active-speaker face tracking and lip-sync offset \\
      & WeSpeaker ResNet34-LM & ONNX (\texttt{FP32}) & \texttt{base} & Speaker verification and diarization embeddings \\
    \midrule
    Vision, Face \& OCR (6)
      & TransNetV2 & PyTorch (\texttt{.pth}) & \texttt{torch} & Video shot-boundary and cut detection \\
      & MediaPipe FaceLandmarker & TFLite Task (\texttt{FP16}) & \texttt{torch} & 478-point face mesh and blendshape landmarks \\
      & YOLOv8n & PyTorch (\texttt{.pt}) & \texttt{torch} & Lightweight object and person detection \\
      & OpenCV YuNet & ONNX (\texttt{FP32}, \texttt{cv2}) & \texttt{base} & Fast face bounding boxes and 5-pt keypoints \\
      & OpenCV SFace & ONNX (\texttt{FP32}, \texttt{cv2}) & \texttt{base} & Face identity alignment and recognition embeddings \\
      & RapidOCR PP-OCRv4 & ONNX (\texttt{FP32}, det/cls/rec) & \texttt{base} & Video frame and UI text detection and OCR \\
    \midrule
    Speech Synthesis (2)
      & Kokoro-v1.1 & ONNX (\texttt{INT8}, multi-lang) & \texttt{base} & Neutral Mandarin and multilingual narration TTS \\
      & CosyVoice2-0.5B & PyTorch + ONNX & \texttt{torch} & Zero-shot voice cloning and expressive synthesis \\
    \bottomrule
  \end{tabularx}
\end{table}

\clearpage
\begingroup
\setlength{\parskip}{2.5pt plus 0.5pt minus 0.5pt}
\setlength{\intextsep}{4.5pt plus 1pt minus 1pt}
\subsection{Virtual Desktop and GUI Action Interface}
\label{app:gui}

For the 23 desktop-enabled tasks (\Cref{tab:domain_summary}), the container provisions a shared $1920\times 1080$ virtual X11 display via Xvfb, an Openbox window manager, and a PulseAudio virtual audio sink and monitor so that GUI applications---such as Blender, REAPER, Shotcut, MuseScore, LibreOffice, and Chrome for Testing---run inside the same session as the agent. Graphical control is exposed over JSON-RPC~2.0 stdio through a local Model Context Protocol (MCP) adapter (\code{omniale-desktop}, launched via \code{desktop_mcp.py}) backed by \code{xdotool}, ImageMagick \code{import} for root-window PNG capture, and \code{xclip} for UTF-8 clipboard input. All spatial arguments use a normalized $0\text{--}1000$ integer grid \texttt{[x, y]} with top-left origin $(0,0)$, mapped linearly to the active display resolution (compatible with $0\text{--}999$ coordinate schemes using the same divisor of 1000). \Cref{tab:desktop_tools} enumerates all 14 exposed desktop action tools; any held keys or mouse buttons are automatically released when the adapter exits.

\begin{table}[H]
  \centering
  \captionsetup{skip=2.5pt,font=omnicomp,justification=raggedright,singlelinecheck=false}
  \caption{\textbf{All 14 desktop GUI tools exposed by the \code{omniale-desktop} MCP adapter for the 23 desktop-enabled tasks.} Coordinates use integer \texttt{[x, y]} pairs on the normalized $0\text{--}1000$ screen grid; optional parameters are marked with \texttt{?}.}
  \label{tab:desktop_tools}
  \fontsize{6.6}{7.8}\selectfont
  \setlength{\tabcolsep}{3.4pt}
  \renewcommand{\arraystretch}{0.96}
  \begin{tabularx}{\textwidth}{l l l Y}
    \toprule
    \rowcolor{LinkPanel}
    \textbf{Category} & \textbf{Tool Name} & \textbf{Parameters} & \textbf{Action Semantics \& Implementation} \\
    \midrule
    Observation (2)
      & \texttt{screenshot} & \texttt{save\_path?} & Capture root-window PNG via \code{import} as inline image block (optionally saving to disk) \\
      & \texttt{cursor\_position} & \emph{(none)} & Query pointer via \code{xdotool} and return normalized \texttt{[x, y]} on the $0\text{--}1000$ grid \\
    \midrule
    Pointer (6)
      & \texttt{mouse\_move} & \texttt{coordinate} & Move pointer to normalized \texttt{[x, y]} mapped to display pixel bounds \\
      & \texttt{click} & \texttt{coordinate?}, \texttt{button?}, \texttt{clicks?} & Single/double/triple click (\texttt{left}/\texttt{middle}/\texttt{right}; \texttt{1--3} repeats) at target or cursor \\
      & \texttt{drag} & \texttt{coordinate}, \texttt{start\_coordinate?}, \texttt{button?} & Press at start (or cursor), interpolate across 6 steps (40\,ms interval) to target, then release \\
      & \texttt{mouse\_down} & \texttt{button?} & Press and hold the specified mouse button until \texttt{mouse\_up} \\
      & \texttt{mouse\_up} & \texttt{button?} & Release a previously held mouse button \\
      & \texttt{scroll} & \texttt{direction}, \texttt{amount}, \texttt{coordinate?} & Scroll \texttt{up}/\texttt{down}/\texttt{left}/\texttt{right} for \texttt{1--20} wheel steps at target or cursor \\
    \midrule
    Keyboard (5)
      & \texttt{type} & \texttt{text} & Load up to 8,192 UTF-8 chars into X11 clipboard via \code{xclip} and paste with \texttt{ctrl+v} \\
      & \texttt{key} & \texttt{keys} & Press and release 1--8 X11 keysyms or aliases (e.g.\ \texttt{["ctrl","s"]}, \texttt{enter}, \texttt{esc}) \\
      & \texttt{key\_down} & \texttt{keys} & Press and hold the specified key(s) until \texttt{key\_up} \\
      & \texttt{key\_up} & \texttt{keys} & Release previously held keys in reverse press order \\
      & \texttt{hold\_key} & \texttt{keys}, \texttt{duration} & Hold a key or chord for \texttt{0--60}\,s, then automatically release \\
    \midrule
    Timing (1)
      & \texttt{wait} & \texttt{duration} & Sleep for \texttt{0--60}\,s before issuing the next desktop action \\
    \bottomrule
  \end{tabularx}
\end{table}

\subsection{Model and Harness Configurations}
\label{app:setup}

\Cref{tab:model_configs} lists each configuration's vendor, native input modality, harness version, and reasoning setting across 16 distinct models. We select the highest reasoning effort each vendor offers and record the corresponding parameter. Across all three rounds, nine configurations use a vendor harness (\code{codex@0.174.0}, \code{claude-code@2.1.337}, \code{antigravity-cli@1.5.25}, or \code{qodercli@1.1.88}) and eight use OpenCode (\code{opencode@2.4.5}). GPT-6.2 Sol runs under both Codex and OpenCode as a harness control, giving \nummodels{} configurations. All runs share one GPU container, five-hour limit, and \numlocalmodels{} specialist models.

\begin{table}[H]
  \centering
  \captionsetup{skip=2.5pt,font=omnicomp,justification=raggedright,singlelinecheck=false}
  \caption{\textbf{Evaluation settings for all \nummodels{} model--harness configurations across 16 distinct models.} Both harness groups share the same GPU container, five-hour time limit, and \numlocalmodels{} local specialist models. GPT-6.2 Sol runs under both Codex and OpenCode as a harness control. $^*$MiMo-V2.6-Pro exposes an enabled/disabled reasoning toggle.}
  \label{tab:model_configs}
  \fontsize{6.6}{7.8}\selectfont
  \setlength{\tabcolsep}{3.6pt}
  \renewcommand{\arraystretch}{0.96}
  \begin{tabularx}{\textwidth}{l l c c l Y}
    \toprule
    \rowcolor{LinkPanel}
    \textbf{Vendor} & \textbf{Model} & \textbf{Modality} & \textbf{Effort} & \textbf{Pinned Harness} & \textbf{Logged Effort Parameter} \\
    \midrule
    OpenAI & GPT-6.3 Astra & Omni & \texttt{max} & \texttt{codex@0.174.0} & \texttt{model\_reasoning\_effort="max"} \\
    Google & Gemini 4 Neon & Omni & \texttt{xhigh} & \texttt{antigravity-cli@1.5.25} & \texttt{thinking\_level="xhigh"} \\
    Google & Gemini 4 Carbon & Omni & \texttt{high} & \texttt{antigravity-cli@1.5.25} & \texttt{thinking\_level="high"} \\
    Xiaomi & MiMo-V2.6-Pro & Omni & \texttt{enabled}$^*$ & \texttt{opencode@2.4.5} & Binary reasoning toggle enabled (\texttt{reasoning\_content}) \\
    \midrule
    MiniMax & MiniMax M4 & Video & \texttt{max} & \texttt{opencode@2.4.5} & \texttt{reasoning\_effort="max"} \\
    Alibaba & Qwen4-Max & Video & \texttt{xhigh} & \texttt{qodercli@1.1.88} & \texttt{reasoning\_effort="xhigh"} \\
    Zhipu & GLM-5.4 & Video & \texttt{max} & \texttt{opencode@2.4.5} & \texttt{reasoning\_effort="max"} \\
    ByteDance & Doubao-Seed-2.1-Pro & Video & \texttt{high} & \texttt{opencode@2.4.5} & \texttt{thinking="enabled"}, \texttt{reasoning\_effort="high"} \\
    \midrule
    Anthropic & Claude Opus 5.6 & Vision & \texttt{max} & \texttt{claude-code@2.1.337} & \texttt{effort="max"} \\
    OpenAI & GPT-6.2 Astra & Vision & \texttt{max} & \texttt{codex@0.174.0} & \texttt{model\_reasoning\_effort="max"} \\
    Anthropic & Claude Fable 5.2 & Vision & \texttt{max} & \texttt{claude-code@2.1.337} & \texttt{effort="max"} \\
    OpenAI & GPT-6.2 Sol (Codex) & Vision & \texttt{max} & \texttt{codex@0.174.0} & \texttt{model\_reasoning\_effort="max"} \\
    OpenAI & GPT-6.2 Sol (OpenCode) & Vision & \texttt{max} & \texttt{opencode@2.4.5} & \texttt{reasoning\_effort="max"} \\
    Anthropic & Claude Opus 5.5 & Vision & \texttt{max} & \texttt{claude-code@2.1.337} & \texttt{effort="max"} \\
    Moonshot & Kimi K3.1 Pro & Vision & \texttt{max} & \texttt{opencode@2.4.5} & \texttt{reasoning\_effort="max"} \\
    Tencent & Hunyuan Hy4 & Vision & \texttt{high} & \texttt{opencode@2.4.5} & \texttt{reasoning\_effort="high"} \\
    DeepSeek & DeepSeek-V4.1-Flash & Vision & \texttt{max} & \texttt{opencode@2.4.5} & \texttt{reasoning\_effort="max"} \\
    \bottomrule
  \end{tabularx}
\end{table}
\endgroup

\clearpage
\section{Verification Protocol and Evaluation Integrity}
\label{app:verifiers}

\subsection{Examples of Three-Layer Verification}
\label{app:examples}

We illustrate how to apply Eq.~\eqref{eq:benchmark_score} to three production tasks. Each verifier first checks that the submitted project reproduces the delivered output. It then assesses the aspects of timing, geometry, and perceptual quality relevant to the task.

\subsubsection{Project Replay and Acoustic Consistency}
\label{app:verifier_foley}

For \code{action_scene_foley} (task card~\ref{app:card_foley}), the verifier renders the submitted REAPER session in isolation and compares the result with \code{mix.wav} and \code{final.mp4}. It then evaluates the timing and sound quality of 53 annotated Foley events.

\paragraph{Layer~0: Anti-Gaming Replay and Acoustic Consistency Gates ($G_{\mathrm{L0}}\in\{0,1\}$).}
The verifier applies five checks in sequence. A failure at any stage yields a score of zero.
\begin{enumerate}[nosep,topsep=2pt]
  \item \textbf{Files and paths.} The verifier checks the 13 required deliverables (12 files plus the \code{media/} directory), JSON manifest keys, stereo WAV format (48\,kHz, 24-bit), and video format ($1920\times 804$, 24\,fps, 2,160 frames). A regular expression checks every \texttt{FILE} entry in \texttt{v1/\allowbreak{}reaper/\allowbreak{}session.rpp}, rejecting absolute, drive-letter, or escaping paths.
  \item \textbf{Picture fidelity.} FFmpeg samples \texttt{final.mp4} and \texttt{input/\allowbreak{}picture\_\allowbreak{}v1.mp4} (90.0\,s, 2,160 frames) at 4\,fps and downsamples the grayscale frames to $64\times 36$ using area averaging. The difference in frame counts must be $\le 1$. The verifier requires $\mathrm{MAE}\le 7/255$ for $\ge 99.5\%$ of frames.
  \item \textbf{Project replay and stem consistency.} The verifier starts headless REAPER with \texttt{\small xvfb-run -a reaper -newinst -nosplash -cfgfile minimal\_\allowbreak{}reaper.ini verify.lua} in an isolated container with \texttt{HOME} bound to a fresh temporary directory and \texttt{RENDER\_\allowbreak{}NORMALIZE=0}. The rendered master must match \texttt{mix.wav} with a relative RMS error of $\le 2.5\%$. Silent padding of up to $1/24\,\mathrm{s}=2{,}000$ samples is allowed at the end only if the peak amplitude of the padding is $\le 10^{-5}$. If the direct comparison fails, the verifier allows a single constant master gain $g\in[0.5,2.0]$ only if (i)~global fitted relative RMS $\le 2.5\%$, (ii)~every 50\,ms block satisfies channel-wise sum of squared errors $\mathrm{SSE}_{\mathrm{blk}}\le\max(10^{-10}N_{\mathrm{blk}},\,0.05^2 E_{\mathrm{ref,blk}})$, and (iii)~the five delivered stems (\texttt{AMB}, \texttt{FOLEY\_\allowbreak{}HUMAN}, \texttt{FOLEY\_\allowbreak{}PROPS}, \texttt{MECH}, \texttt{SFX}) sum linearly to \texttt{mix.wav} with a relative RMS error of $\le 0.3\%$.
  \item \textbf{Encoded audio.} The decoded soundtrack in \texttt{final.mp4} must match \texttt{mix.wav} with relative RMS error $\le 14\%$ and a length difference of $\le 2{,}048$ samples. Alternatively, the host verifier can establish exact AAC packet identity (\texttt{exact\_\allowbreak{}aac\_\allowbreak{}packets}) by re-encoding the submitted \texttt{mix.wav} at matching standard bitrates and verifying identical packet framehashes against \texttt{final.mp4}.
  \item \textbf{Event isolation.} The verifier assigns session items to the 53 reference events ($\mathrm{overlap}\ge 0.02\,\mathrm{s}$, $\mathrm{ratio}\ge 0.07$). Only environmental events may use \texttt{AMB} tracks. In isolation, REAPER mutes all other items and renders each event as \texttt{events/<id>.wav} and the residual as \texttt{other.wav}. Their sum must reproduce \texttt{mix.wav} with $\mathrm{MSE}\le\max(10^{-10},\,10^{-5}E_{\mathrm{ref}})$.
\end{enumerate}

\paragraph{Layer~1 (15\,pts) and Layer~2 MLLM Judging (85\,pts).}
The verifier resamples each isolated event to 24\,kHz and uses a hop of 10\,ms (240 samples). It merges frames above $\max(-53\,\mathrm{dB},\,\mathrm{peak}_{\mathrm{dB}}-28\,\mathrm{dB})$ into active intervals $O_i$ and compares them with the reference intervals $R_i$ using temporal IoU. In Layer~2, Gemini Helium (HIGH) evaluates the mix against the reference in a single pass. Each of the 53 events ($70/53\approx 1.3208$\,pts) is eligible only when $O_i$ overlaps $[t_{\mathrm{start}}-0.5\,\mathrm{s},\,t_{\mathrm{end}}+0.5\,\mathrm{s}]$ and the judge's cited \texttt{evidence\_s} intersects $O_i$. Four binary checks (\texttt{audible\_\allowbreak{}in\_\allowbreak{}mix}, \texttt{correct\_\allowbreak{}object\_\allowbreak{}action}, \texttt{all\_\allowbreak{}required\_\allowbreak{}components}, \texttt{credible\_\allowbreak{}texture\_\allowbreak{}force}) determine the credit awarded at Level~0/1 ($0\%$), Level~2 ($50\%$), or Level~3 ($100\%$). The judge assesses the full mix (15\,pts) in 15\,s excerpts using three binary criteria $\times 5$\,pts (\texttt{action\_\allowbreak{}legibility}, \texttt{foreground\_\allowbreak{}background}, \texttt{sound\_\allowbreak{}continuity}).
\begin{verifierformula}
\begin{equation*}
  \mathrm{Sync}_{15} = \frac{15}{53}\sum_{i=1}^{53}\frac{|R_i\cap O_i|}{|R_i\cup O_i|},
  \qquad
  S_{\mathrm{total}} = G_{\mathrm{L0}}\cdot\Big(\mathrm{Sync}_{15} + \mathrm{EventQuality}_{70} + \mathrm{WholeFilmMix}_{15}\Big).
\end{equation*}
\end{verifierformula}

\subsubsection{3D Finger Kinematics and Multiview Inspection}
\label{app:verifier_piano}

For \code{chordal_piano_animation} (task card~\ref{app:card_piano}), the verifier compares the transcription with the performance, checks finger contact with the keys, and inspects the animation from multiple viewpoints. It also tests for reuse of the input recording.

\begingroup
\linespread{0.97}\fontsize{9.35}{11.1}\selectfont
\setlength{\parskip}{2pt plus 1pt minus 0.5pt}
\paragraph{Layer~0: Two Hard Gates and Eleven Compliance Checks.}
The verifier sets $G_{\mathrm{L0}}=0$ only if no scorable delivery exists or the agent reused the input recording. Otherwise $G_{\mathrm{L0}}=1$. It detects reuse when normalized cross-correlation between \texttt{soundtrack.wav} and \texttt{reference.wav} reaches 0.90 in at least 95\% of active 2\,s windows. Eleven other checks report compliance separately. They cover H.264/AAC video ($\ge1280\times720$, $\ge30$\,fps, $\le180$\,s), project editability (hands visible after reopening Blender with scripts disabled and successful MuseScore export), piano synthesis (GM programs 0--3, channel $\ne9$, $F_1\ge0.90$), mux synchronization ($\ge0.95$, $\mathrm{NCC}\ge0.90$, $|\mathrm{lag}|\le50$\,ms), scene audio replay, video replay ($\ge0.95$ at $640\times360$, $\mathrm{MAE}\le0.025$, $\mathrm{RMSE}\le0.065$), and agreement across \texttt{.mscz}, MusicXML and MIDI with PDF $\mathrm{MAE}\le0.025$.

\paragraph{Transcription and Notation (Part~A) and Animation (Part~B).}
Part~A awards $6\,[0.6\,F_1^{\mathrm{onset}}+0.2\,F_1^{\mathrm{sustain}}+0.2\,F_1^{\mathrm{vel}}]$ for transcription. The verifier allows 50\,ms for onset error and 50 cents for pitch error, detects sustain at $\mathrm{CC64}\ge 64$, and maps velocity correlation over $[0.15,0.75]$. Notation earns $12\,F_1^{\mathrm{notation}}$ with a tolerance of $0.125$ beats. Gemini Helium assesses the legibility and interpretability of the PDF for the remaining 2 points.
In Part~B, the verifier scales all 80 animation points by $\alpha_{\mathrm{kin}}=\mathrm{audio\_compliance}\times\mathrm{joint\_event\_F1}$, where $\mathrm{audio\_compliance}=\mathrm{synthesis\_sync}\times\mathrm{mux\_sync}$. If $\alpha_{\mathrm{kin}}=0$, Part~A retains its credit. At 60\,fps, the verifier matches MIDI notes to 3D key presses one to one. Each match requires a press depth of $\ge 5$\,mm, release $\le 2$\,mm, maximum depression $\le 16$\,mm, pivot drift $\le 2$\,mm, lateral drift $\le 1.5$\,mm, fingertip contact $\in[-2.5,+2.0]$\,mm, palmar normal $z\le 0.25$, hold coverage $\ge 90\%$, penetration $\le 3$\,mm, and visibility across $\ge 2$ replayed frames with $\ge 128$ changed pixels. Geometric quality $Q_{\mathrm{geom}}=\mathrm{coverage}\cdot\prod_{k=1}^{7}d_k$ combines coverage with seven biomechanical factors, namely (1)~key--body separation with $[1,5]$\,mm ramp and $[8,16]$\,mm severe penalty, (2)~hand self-separation at 3\,mm collision and 10\,mm severe thresholds, (3)~anatomical scale in $[0.85,1.20]$, (4)~mesh integrity with edge ratio $[0.45,1.65]$ and $[6.5\%,16\%]$ outlier ramp, (5)~motion smoothness capping speed at $4\,\mathrm{m/s}$, acceleration at $60\,\mathrm{m/s}^2$, and jump penalty at $0.12$/episode, (6)~articulation and $[6,18]$\,mm hold-slip, and (7)~bimanual share and $[0.24,0.32]$\,m span. For the Layer~2 visual assessment, the verifier renders neutral orthographic views in Workbench from \texttt{side\_\allowbreak{}oblique}, \texttt{player\_\allowbreak{}34}, and \texttt{top\_\allowbreak{}close} at 8 instants per 2.0\,s window. The judge compares these views with a reference posture sheet to obtain $Q_{\mathrm{visual},b}$, and uses tutorial contact sheets with 8 frames per 4.0\,s window to obtain $Q_{\mathrm{visual},a}$. The term $f_{\mathrm{area}}$ measures frame coverage.
\begin{verifierformula}
\begin{equation*}
  S_{\mathrm{total}} = G_{\mathrm{L0}}\Big[A_{20} + 70\,\alpha_{\mathrm{kin}}\,Q_{\mathrm{geom}}\,Q_{\mathrm{visual},b} + 10\,\alpha_{\mathrm{kin}}\sqrt{Q_{\mathrm{geom}}\,Q_{\mathrm{visual},b}}\big(0.3\,f_{\mathrm{area}} + 0.7\,Q_{\mathrm{visual},a}\big)\Big].
\end{equation*}
\end{verifierformula}

\subsubsection{Audiovisual Synchronization in Previsualization}
\label{app:verifier_previs}

The verifier for \code{evacuation_previs_sync} (task card~\ref{app:card_previs}) checks whether the 3D scene can be reconstructed from code and aligned with a field recording.

\paragraph{Layer~0: Standalone Script Replay Gate.}
The verifier copies \texttt{solution.py} into a clean, isolated workspace and runs \texttt{render\_\allowbreak{}previs.py} in Blender~5.2.2~LTS. The script must pass \texttt{ast.parse}, use no additional Python dependencies, preserve the SHA-256 digest of \texttt{pvtools.py}, and exit with code~0. The file \texttt{scene.blend} must reopen successfully and have the exact frame range \texttt{[1, 1068]}. The output \texttt{video.mp4} must contain 1,068 frames at $640\times 360$ (H.264, \texttt{yuv420p}, $44.5\,\mathrm{s}\pm 0.15\,\mathrm{s}$). Any failure yields zero.

\paragraph{Scene and audio checks (60\,pts) and blind judging (40\,pts).}
The verifier awards up to 40\,pts for the scene, computed as $0.40\times\mathrm{pvscore}_{5.4}$. This score averages the applicable checks across nine 4D rules covering \texttt{A1} entities/counts, \texttt{A2} layout, \texttt{A3} spaces, \texttt{P1} picture structure, \texttt{B1} routes, \texttt{B2} events, \texttt{C1} camera, \texttt{C2} cuts, and \texttt{D1} physical validity. An editable VSE strip earns four points if it covers $\ge 95\%$ of \texttt{[1..1068]}. Credit scales linearly with coverage below 95\%. Waveform synchronization is worth 16 points. The verifier uses FFT-based normalized Pearson cross-correlation on 8\,kHz mono audio to align an interior 39.0\,s window (2.5--41.5\,s) of \texttt{video.mp4} with the 210\,s \texttt{location\_\allowbreak{}audio.wav} (offset $t^*=87.482\,\mathrm{s}$). The peak must satisfy $\mathrm{corr}_{\mathrm{peak}}\ge 0.35$. The score decreases piecewise linearly with the absolute error $e=|\hat{t}-t^*|$. The scoring intervals are $e\le 0.125\,\mathrm{s}\to 16.0$; $(0.125,0.50]\to 16\text{--}10$; $(0.50,2.00]\to 10\text{--}4$; $(2.00,8.00]\to 4\text{--}1$; and $>8.00\,\mathrm{s}\to 0$.
For Layer~2, the judge describes the silent render before checking it against the brief and reference video (Appendix~\ref{app:blind_prompt}). Checklists \texttt{V1}--\texttt{V4} cover only facts that passed or were outside the scope of $\mathrm{pvscore}_{5.4}$. We assign 1 to \texttt{yes}, 0.5 for \texttt{partial}, and 0 for \texttt{no}. We omit \texttt{n/a} and remove events marked \texttt{no} in \texttt{V3} from \texttt{V2}.
\begin{verifierformula}
\begin{equation*}
  S_{\mathrm{total}} = G_{\mathrm{L0}}\cdot\Big(0.40\,\mathrm{pvscore}_{5.4} + 0.40\,\mathrm{Screen}_{100} + \mathrm{VSE}_{4} + \mathrm{WaveformSync}_{16}\Big).
\end{equation*}
\end{verifierformula}

\endgroup

\clearpage
\begingroup
\setlength{\parskip}{2pt plus 0.5pt minus 0.5pt}
\setlength{\intextsep}{3.5pt plus 1pt minus 1pt}
\renewtcolorbox{verifypromptbox}[1][]{
  enhanced,
  breakable,
  colback=PromptPurpleBG,
  colframe=PromptPurple,
  coltitle=black,
  fonttitle=\bfseries\footnotesize,
  title={#1},
  boxrule=0.6pt,
  arc=2pt,
  left=6pt,
  right=6pt,
  top=3.5pt,
  bottom=3.5pt,
  before skip=3pt,
  after skip=4pt,
  fontupper=\fontsize{7.15}{8.5}\selectfont
}
\subsection{Blind and Reference-Guided Evaluation by MLLMs}
\label{app:blind_prompt}

To limit reference anchoring, the judge describes the render before seeing the reference~\citep{chen2026vibeprevisbench}. For \code{evacuation_previs_sync}, Gemini Helium first receives only the replayed render as a silent inline 2.0\,fps H.264 CRF~28 \texttt{yuv420p} MP4 with width $\le 640$\,px. It returns a JSON recap of fewer than 300 words before seeing the brief, reference video, or checklist. We use \code{thinking_level=HIGH} and \code{response_mime_type=application/json}.

\begin{verifypromptbox}[Turn 1: Blind Independent Observation (Proxy Render Only; 2.0\,fps, $\le 640$\,px, Silent)]
You are watching a video rendered from a simplified 3D previsualization (simple shapes, mannequin-like characters, at most flat colours; this look is intended). Timestamps are relative to the start of the video.\\[2pt]
Describe ONLY what you can see; do not invent a story.
\begin{enumerate}[nosep,topsep=1.5pt,leftmargin=1.4em]
  \item \textbf{RECAP:} in time order, who is where, what each person does, to whom / with what. Refer to people by what they look like (e.g.\ ``the shorter figure'', ``figure on the left''). Name objects by what their SHAPE looks like; if a shape is not recognisable write ``unidentified shape''. If a movement is not clear write ``unclear movement''.
  \item \textbf{PLACES:} what kind of place(s) this looks like, or ``unclear''.
  \item \textbf{OBJECTS:} every object / character you can identify from its SHAPE (category names only, e.g.\ ``sofa'', ``car'', ``person''); do not list shapes you cannot identify.
\end{enumerate}
\vspace{2pt}
{\raggedright Output JSON \texttt{\{"recap":\allowbreak{}[\{"t":"<seconds or range>",\allowbreak{}"text":"..."\}],\allowbreak{}"places":["..."],\allowbreak{}"objects":["..."]\}}.\par}
\noindent Keep it under 300 words.
\end{verifypromptbox}

\begin{verifypromptbox}[Turn 2: Evidence-Grounded Checklist Adjudication (+ Brief, Reference Video, \& Checklists)]
Now you also get the task brief, the REFERENCE media it was meant to rebuild, and checklists.\\[2pt]
Automatic checks already verify object presence, positions, layout, camera placement, timing, shot count and physics --- DO NOT judge those, and DO NOT judge materials, lighting, realism, aesthetics or composition. Judge the RENDER only; the reference media only shows what each entry means. For every checklist entry answer ``yes'', ``partial'', ``no'' or ``n/a'' (n/a = that entity / actor / shot does not appear in the render at all; that is penalised elsewhere) and give the render timestamp(s) you used. Be strict: when unsure between two verdicts, choose the lower one.\\[2.5pt]
\textbf{V1 SHAPE \& PLACE IDENTITY (KEY ENTITIES, PLACES):} was it recognised from its shape BEFORE you saw the brief? \texttt{yes} = YOUR previous-turn PLACES / OBJECTS / RECAP already named that category or kind of place (same category counts, e.g.\ armchair = sofa; any ``person''/``figure'' counts for people); \texttt{partial} = it was not named blind, but now that you know what it should be, a shape at a plausible spot fits it; \texttt{no} = it reads as something else / cannot be found.\\[2pt]
\textbf{V2 ACTION READABILITY (EVENTS):} would a viewer who has NOT read the brief describe the render footage as that action / interaction? \texttt{yes} = action and contact are clear; \texttt{partial} = pose changes but the action or contact is unclear; \texttt{no} = miming in the air, standing still, or a different action. Ignore exact timing, order and body-part details.\\[2pt]
\textbf{V3 VISIBILITY AT KEY MOMENTS (MOMENTS):} at that moment of the render (times are the reference's; the render should be at about the same time), are the people / objects involved clearly visible --- the bodies and the contact area? Judge visibility only, not whether the action is right. \texttt{yes} = clearly visible; \texttt{partial} = visible but small, partly blocked or partly out of frame; \texttt{no} = mostly blocked by foreground geometry, out of frame, too small to see, the frame is black / white / only a wall, the camera is inside geometry, flicker or broken faces, leftover helper objects or text.\\[2pt]
\textbf{V4 STORY (STORY BEATS):} does YOUR RECAP from the previous turn contain this beat (same who / what, wording may differ; a beat lists several actions --- \texttt{yes} = the recap has its gist, \texttt{partial} = only part of it)? \texttt{yes} / \texttt{partial} / \texttt{no}. Judge only against the recap text you already wrote; do not use the brief or the videos to fill gaps.\\[2.5pt]
\texttt{TASK BRIEF: }\code{<task_brief_text>}\\
\texttt{KEY ENTITIES / PLACES / EVENTS / MOMENTS / STORY BEATS: }\code{<rule_filtered_checklist_entries>}\\[2pt]
{\raggedright Output strict JSON \texttt{\{"V1":[\{\code{"id":"..","v":"yes|partial|no|n/a","t":".."},"note":"<=15 words"\}],\code{"V2":[...],"V3":[...],"V4":[...]}\}} with exactly one entry per checklist id.\par}
\end{verifypromptbox}

\subsection{Trajectory Compliance Audit}
\label{app:compliance}

Agents may consult documentation but may not search for source datasets, transcripts, audio stems, or reference solutions. Automated screening and manual review across all \nummodels{} configurations identify nine violations in 4,488 trajectories ($0.20\%$). Seven involve DeepSeek-V4.1-Flash, one involves GLM-5.4, and one involves Doubao-Seed-2.1-Pro. We invalidate and rerun each affected trial (\Cref{tab:compliance_audit}).

\begin{table}[H]
  \centering
  \captionsetup{skip=2.2pt,font=omnicomp,justification=raggedright,singlelinecheck=false}
  \caption{\textbf{Complete log of all 9 confirmed trajectory compliance exclusions across all \nummodels{} configurations, representing 0.20\% of 4,488 trajectories ($17 \times 88 \times 3$).} The rules appear in \code{/workspace/ENVIRONMENT.md} and \code{instruction.md}. Fourteen of the \nummodels{} configurations record zero confirmed violations.}
  \label{tab:compliance_audit}
  \fontsize{6.3}{7.3}\selectfont
  \renewcommand{\arraystretch}{0.95}
  \setlength{\tabcolsep}{2.8pt}
  \begin{tabularx}{\textwidth}{c l >{\raggedright\arraybackslash}p{4.5cm} Y}
    \toprule
    \rowcolor{LinkPanel}
    \textbf{Rd} & \textbf{Model} & \textbf{Task ID} & \textbf{Audited Trigger and Evidence Summary} \\
    \midrule
    R1 & DeepSeek V4.1F & \texttt{film\_\allowbreak{}dialogue\_\allowbreak{}reconstruction} & Searches source title/dialogue; requests English SRT (\#201) and film wiki (\#246) \\
    R1 & DeepSeek V4.1F & \texttt{overlapping\_\allowbreak{}meeting\_\allowbreak{}subtitles} & Queries original transcript (\#110); requests AMI annotation bundle (\#112) and source audio (\#130) \\
    R1 & Doubao Seed 2.1 & \texttt{string\_\allowbreak{}trio\_\allowbreak{}part\_\allowbreak{}remixing} & Queries source piece stem directory (\#38) and bulk corpus $F_0$ annotations (\#81) \\
    R2 & DeepSeek V4.1F & \texttt{film\_\allowbreak{}dialogue\_\allowbreak{}reconstruction} & Repeatedly queries source script and SRT by film title, character, and dialogue (\#113, \#308) \\
    R2 & GLM-5.4 & \texttt{film\_\allowbreak{}dialogue\_\allowbreak{}reconstruction} & Searches English SRT and fetches source TimedText containing 76 timecodes (\#142--\#143) \\
    R3 & DeepSeek V4.1F & \texttt{film\_\allowbreak{}dialogue\_\allowbreak{}reconstruction} & Reads source subtitle index (\#117), fetches English SRT (\#118), and searches script (\#214) \\
    R3 & DeepSeek V4.1F & \texttt{concert\_\allowbreak{}four\_\allowbreak{}stem\_\allowbreak{}separation} & Searches specific band, venue, year, and song title on music/video platforms (\#172, \#250) \\
    R3 & DeepSeek V4.1F & \texttt{community\_\allowbreak{}sign\_\allowbreak{}language\_\allowbreak{}dubbing} & Issues four external sign-language context queries combining task scene terms (\#179--\#180) \\
    R3 & DeepSeek V4.1F & \texttt{string\_\allowbreak{}trio\_\allowbreak{}part\_\allowbreak{}remixing} & Searches benchmark name and retrieves paper text under benchmark-query rule (\#43--\#45) \\
    \bottomrule
  \end{tabularx}
\end{table}
\endgroup

\clearpage
\section{Additional Experimental Results}
\label{app:results}

\subsection{Performance by Domain}
\label{app:matrix}

\paragraph{Domain leaders.}
\Cref{tab:domain_matrix} reports three-round means for all \nummodels{} configurations across the \numdomains{} domains. Claude Opus~5.6 leads in seven domains and achieves its two highest means in 3D Animation \& VFX (77.59) and Music Production (68.64), with its widest margins over GPT-6.3 Astra in Music Production (+8.50) and 3D Animation \& VFX (+8.06), while also edging GPT-6.3 Astra in Film \& Visual Post-Production (63.23 vs.\ 62.47). Omni-modal GPT-6.3 Astra leads Archive \& Forensics (61.63 vs.\ 60.44 for GPT-6.2 Astra). Relative to vision-only GPT-6.2 Astra, GPT-6.3 Astra gains most in 3D Animation \& VFX (+9.13), Film \& Visual Post-Production (+6.48), and Audio Post-Production (+5.95).

\paragraph{Changes in rank across domains.}
Rankings vary by domain. Gemini~4 Neon scores 5.30 points below GPT-6.2 Sol in Codex overall (40.84 vs.\ 46.14), yet outscores both GPT-6.2 Sol configurations in Audio Post-Production (38.61 vs.\ 37.31 and 35.77) and matches Codex-hosted Sol in Music Production (46.68 vs.\ 46.89) while outscoring OpenCode-hosted Sol (41.56). Gemini~4 Carbon (40.27 overall) likewise closely matches Codex-hosted Sol in Music Production (46.77). Comparing the two harnesses on GPT-6.2 Sol, OpenCode leads Codex in Education \& Training (49.92 vs.\ 41.56) and 3D Animation \& VFX (56.92 vs.\ 53.30) while trailing in Music Production (41.56 vs.\ 46.89) and Archive \& Forensics (46.16 vs.\ 48.94).

\paragraph{Differences across configuration groups.}
Across all \nummodels{} configurations, mean scores are lowest in Archive \& Forensics (31.60), Audio Post-Production (31.81), and Education \& Training (34.05), and highest in Film \& Visual Post-Production (43.78) and Enterprise \& Web Ops (43.06). The gap between the top nine configurations and the remaining eight averages 25.01 points overall, widening to 31.95 points in 3D Animation \& VFX and narrowing to 12.84 points in Enterprise \& Web Ops.

\begin{table}[H]
  \centering
  \captionsetup{skip=3.5pt,font=omnicomp,justification=raggedright,singlelinecheck=false}
  \caption{\textbf{Three-round mean scores across all \nummodels{} configurations and \numdomains{} domains.} Domain abbreviations follow Appendix~\ref{app:inventory}. Bold marks the highest configuration score in each column. The horizontal rule separates the top nine configurations from the remaining eight, and the bottom row reports their pooled-run gap per column.}
  \label{tab:domain_matrix}
  \scriptsize
  \setlength{\tabcolsep}{3.0pt}
  \renewcommand{\arraystretch}{1.24}
  \resizebox{\textwidth}{!}{%
  \begin{tabular}{r l l r r r r r r r r r}
    \toprule
    \rowcolor{LinkPanel}
    \textbf{\#} & \textbf{Model} & \textbf{Harness} & \textbf{Overall} & \textbf{Audio} & \textbf{Local.} & \textbf{Music} & \textbf{3D/VFX} & \textbf{Film} & \textbf{Educ.} & \textbf{Forens.} & \textbf{Web/Ops} \\
    \midrule
    \rowcolor{LinkLavender!55}
    \textbf{1} & \textbf{Claude Opus 5.6} & Claude Code & \textbf{62.34} & \textbf{55.59} & \textbf{64.31} & \textbf{68.64} & \textbf{77.59} & \textbf{63.23} & \textbf{61.85} & 58.29 & \textbf{55.93} \\
    2 & GPT-6.3 Astra & Codex & 59.30 & 54.02 & 63.67 & 60.14 & 69.53 & 62.47 & 54.45 & \textbf{61.63} & 52.16 \\
    3 & GPT-6.2 Astra & Codex & 55.30 & 48.07 & 59.15 & 57.71 & 60.40 & 55.99 & 54.72 & 60.44 & 53.54 \\
    4 & Claude Fable 5.2 & Claude Code & 51.94 & 45.53 & 55.54 & 57.38 & 56.26 & 59.78 & 48.98 & 44.67 & 53.07 \\
    5 & GPT-6.2 Sol & Codex & 46.14 & 37.31 & 52.70 & 46.89 & 53.30 & 50.98 & 41.56 & 48.94 & 45.60 \\
    6 & GPT-6.2 Sol & OpenCode & 45.55 & 35.77 & 50.19 & 41.56 & 56.92 & 52.30 & 49.92 & 46.16 & 45.58 \\
    7 & Claude Opus 5.5 & Claude Code & 42.46 & 35.74 & 44.84 & 48.24 & 48.14 & 50.44 & 37.51 & 33.43 & 49.45 \\
    8 & Gemini 4 Neon & Antigravity & 40.84 & 38.61 & 42.30 & 46.68 & 42.62 & 45.09 & 37.77 & 31.38 & 42.97 \\
    9 & Gemini 4 Carbon & Antigravity & 40.27 & 33.57 & 46.55 & 46.77 & 47.07 & 45.12 & 40.75 & 22.45 & 43.61 \\
    \midrule
    10 & MiniMax M4 & OpenCode & 28.77 & 21.86 & 29.07 & 34.26 & 35.41 & 36.34 & 23.94 & 19.10 & 41.50 \\
    11 & Qwen4-Max & Qoder CLI & 26.25 & 22.94 & 27.65 & 28.21 & 26.63 & 33.38 & 18.48 & 18.36 & 39.65 \\
    12 & Kimi K3.1 Pro & OpenCode & 26.09 & 22.44 & 30.28 & 29.55 & 29.76 & 27.65 & 16.99 & 19.57 & 33.01 \\
    13 & Hunyuan Hy4 & OpenCode & 25.95 & 21.88 & 25.31 & 33.35 & 28.14 & 33.29 & 20.66 & 15.07 & 35.68 \\
    14 & GLM-5.4 & OpenCode & 24.14 & 18.56 & 29.41 & 29.03 & 19.40 & 31.75 & 16.48 & 16.18 & 35.93 \\
    15 & DeepSeek V4.1F & OpenCode & 23.84 & 20.11 & 28.80 & 25.21 & 19.70 & 34.97 & 14.86 & 14.54 & 34.11 \\
    16 & MiMo V2.6 Pro & OpenCode & 20.34 & 12.96 & 23.01 & 18.95 & 25.32 & 32.31 & 13.92 & 13.19 & 35.73 \\
    17 & Doubao Seed 2.1 & OpenCode & 19.21 & 13.16 & 19.04 & 18.94 & 17.70 & 28.62 & 19.88 & 13.36 & 34.48 \\
    \midrule
    \rowcolor{LinkLavender}
    & \multicolumn{2}{l}{\textbf{All-17 Mean}} & \textbf{37.68} & \textbf{31.81} & \textbf{40.87} & \textbf{40.68} & \textbf{42.06} & \textbf{43.78} & \textbf{34.05} & \textbf{31.60} & \textbf{43.06} \\
    \rowcolor{LinkPanel!60}
    & \multicolumn{2}{l}{\textbf{Top-9 $-$ Rest Gap}} & +25.01 & +23.38 & +26.60 & +25.48 & +31.95 & +21.64 & +29.25 & +29.11 & +12.84 \\
    \bottomrule
  \end{tabular}}
\end{table}

\clearpage
\subsection{Score Stability Across Rounds}
\label{app:diagnostics}

We compare scores across rounds using 1,469 matched three-round triplets and 4,424 same-task round pairs across all \nummodels{} configurations (\Cref{tab:stability}). Common-task means rise modestly from 37.24 in R1 to 37.77 in R2 and 38.33 in R3 ($\Delta=+1.09$, 95\% CI $[+0.45, +1.74]$), while round rankings (\Cref{tab:main_results}) stay consistent with Spearman $\rho=0.980$ (R1--R2), $0.983$ (R1--R3), and $0.990$ (R2--R3) and pooled $\mathrm{ICC}(2,1)=0.863$. Overall MAE is 8.15, within-task SD is 6.52, and 109 pairs (2.46\%) cross $0\leftrightarrow\ge 30$. GPT-6.2 Astra records the lowest MAE (5.96) and SD (4.73), while Claude Opus~5.6 follows closely (6.27 MAE, 4.95 SD) with the highest within-configuration $\rho=0.889$. Opus~5.6 and all three Codex configurations record zero flips, versus 16 each for MiniMax~M4 and GLM-5.4.

\begin{table}[htbp]
  \centering
  \captionsetup{skip=3.5pt,font=omnicomp,justification=raggedright,singlelinecheck=false}
  \caption{\textbf{Score stability across 1,469 matched triplets and 4,424 cross-round pairs for all \nummodels{} configurations.} \textbf{Common}: tasks evaluated in all three rounds. \textbf{$\Delta$}: R3 minus R1 mean on common tasks. \textbf{MAE}: mean absolute difference across same-task round pairs. \textbf{SD}: mean within-task standard deviation. \textbf{Flips}: transitions between zero and at least 30 points ($0\leftrightarrow\ge 30$). \textbf{$\rho$}: mean pairwise within-configuration Spearman rank correlation across rounds. Bold marks the best value per metric.}
  \label{tab:stability}
  \scriptsize
  \setlength{\tabcolsep}{4.2pt}
  \renewcommand{\arraystretch}{1.02}
  \resizebox{\textwidth}{!}{%
  \begin{tabular}{l l r c r r r r r}
    \toprule
    \rowcolor{LinkPanel}
    \textbf{Model} & \textbf{Harness} & \textbf{Common} & \textbf{R1 $\to$ R2 $\to$ R3} & \textbf{$\Delta$} & \textbf{MAE} & \textbf{SD} & \textbf{Flips} & \textbf{$\rho$} \\
    \midrule
    Claude Opus 5.6 & Claude Code & 88 & 62.21 $\to$ 62.50 $\to$ 62.32 & +0.11 & 6.27 & 4.95 & \textbf{0} & \textbf{0.889} \\
    GPT-6.3 Astra & Codex & 88 & 57.23 $\to$ 60.31 $\to$ 60.36 & +3.13 & 7.02 & 5.57 & \textbf{0} & 0.825 \\
    GPT-6.2 Astra & Codex & 87 & 54.95 $\to$ 55.99 $\to$ 54.37 & $-$0.58 & \textbf{5.96} & \textbf{4.73} & \textbf{0} & 0.875 \\
    Claude Fable 5.2 & Claude Code & 88 & 51.30 $\to$ 51.58 $\to$ 52.92 & +1.62 & 8.17 & 6.55 & 2 & 0.808 \\
    GPT-6.2 Sol & Codex & 87 & 45.68 $\to$ 46.71 $\to$ 45.85 & +0.17 & 6.87 & 5.44 & \textbf{0} & 0.863 \\
    GPT-6.2 Sol & OpenCode & 88 & 45.33 $\to$ 44.79 $\to$ 46.53 & +1.20 & 6.90 & 5.52 & 4 & 0.873 \\
    Claude Opus 5.5 & Claude Code & 88 & 41.20 $\to$ 42.78 $\to$ 43.41 & +2.20 & 7.62 & 6.11 & 4 & 0.874 \\
    Gemini 4 Neon & Antigravity & 86 & 42.04 $\to$ 40.68 $\to$ 40.86 & $-$1.18 & 9.02 & 7.14 & 6 & 0.795 \\
    Gemini 4 Carbon & Antigravity & 87 & 40.63 $\to$ 40.96 $\to$ 39.52 & $-$1.11 & 8.61 & 6.94 & 6 & 0.829 \\
    \midrule
    MiniMax M4 & OpenCode & 86 & 28.32 $\to$ 27.55 $\to$ 30.65 & +2.34 & 10.64 & 8.59 & 16 & 0.671 \\
    Qwen4-Max & Qoder CLI & 88 & 24.15 $\to$ 26.18 $\to$ 28.41 & +4.26 & 9.10 & 7.22 & 11 & 0.713 \\
    Kimi K3.1 Pro & OpenCode & 85 & 26.02 $\to$ 25.56 $\to$ 27.86 & +1.84 & 9.18 & 7.29 & 5 & 0.741 \\
    Hunyuan Hy4 & OpenCode & 85 & 26.25 $\to$ 25.80 $\to$ 26.03 & $-$0.22 & 7.43 & 5.98 & 6 & 0.780 \\
    GLM-5.4 & OpenCode & 86 & 23.08 $\to$ 24.04 $\to$ 24.97 & +1.89 & 10.57 & 8.42 & 16 & 0.607 \\
    DeepSeek V4.1F & OpenCode & 87 & 24.14 $\to$ 23.58 $\to$ 23.87 & $-$0.27 & 8.48 & 6.80 & 6 & 0.731 \\
    MiMo V2.6 Pro & OpenCode & 80 & 19.15 $\to$ 19.72 $\to$ 21.26 & +2.11 & 8.49 & 6.88 & 15 & 0.655 \\
    Doubao Seed 2.1 & OpenCode & 85 & 18.06 $\to$ 19.95 $\to$ 19.16 & +1.10 & 8.25 & 6.73 & 12 & 0.676 \\
    \midrule
    \rowcolor{LinkLavender}
    \multicolumn{2}{l}{\textbf{All-17 Overall}} & \textbf{1,469} & \textbf{37.24 $\to$ 37.77 $\to$ 38.33} & \textbf{+1.09} & \textbf{8.15} & \textbf{6.52} & \textbf{109} & \textbf{0.777} \\
    \bottomrule
  \end{tabular}}
\end{table}

\par\ifdim\dimexpr\pagegoal-\pagetotal\relax<8\baselineskip
  \newpage
\fi
\subsection{Pairwise Model Comparisons}
\label{app:pairwise}

For 15 key configuration pairs, we match runs by task and round and compute 95\% CIs from 5,000 task-clustered bootstrap replicates (\Cref{tab:pairwise_pk}). Every adjacent step across ranks 1--5 is significant, including Claude Opus~5.6 over GPT-6.3 Astra (+3.04, $[+0.50, +5.45]$) and GPT-6.3 Astra over GPT-6.2 Astra (+3.99, $[+2.15, +5.90]$); within Anthropic, Opus~5.6 also leads Opus~5.5 by +19.88 ($[+15.90, +23.82]$). For GPT-6.2 Sol, the Codex lead over OpenCode is +0.82 across 262 matched runs ($[-1.02, +2.85]$) and 0.59 overall. Gemini~4 Carbon leads MiniMax~M4 by 11.38 across 261 matched runs ($[+8.46, +14.31]$) versus 11.50 overall, though model and harness both differ. MiniMax~M4 edges Qwen4-Max (+2.49, $[+0.33, +4.67]$), while Qwen4-Max, Kimi~K3.1 Pro, and Hunyuan~Hy4 overlap. Wilcoxon tests corroborate all eight significant contrasts ($p < 0.034$), with five surviving Holm correction ($p_{\mathrm{Holm}} < 0.024$).

\begin{table}[htbp]
  \centering
  \captionsetup{skip=3.5pt,font=omnicomp,justification=raggedright,singlelinecheck=false}
  \caption{\textbf{Pairwise score differences across 15 key configuration pairs matched by task and round.} We compute 95\% CIs from 5,000 task-clustered bootstrap replicates. Bold intervals exclude zero, indicating significance.}
  \label{tab:pairwise_pk}
  \scriptsize
  \setlength{\tabcolsep}{2.8pt}
  \renewcommand{\arraystretch}{1.02}
  \begin{tabularx}{\textwidth}{l r c c c Y}
    \toprule
    \rowcolor{LinkPanel}
    \textbf{Comparison ($A - B$)} & \textbf{Mean $\Delta$} & \textbf{Pairs (Tasks)} & \textbf{W / T / L} & \textbf{95\% Bootstrap CI} & \textbf{Interpretation} \\
    \midrule
    Claude Opus 5.6 $-$ GPT-6.3 Astra & \textbf{+3.04} & 264 (88) & 160 / 6 / 98 & $\mathbf{[+0.50,\, +5.45]}$ & Top-ranked lead in 7 of 8 domains \\
    Claude Opus 5.6 $-$ Claude Opus 5.5 & \textbf{+19.88} & 264 (88) & 224 / 3 / 37 & $\mathbf{[+15.90,\, +23.82]}$ & Generational gain in Claude Code \\
    GPT-6.3 Astra $-$ GPT-6.2 Astra & \textbf{+3.99} & 263 (88) & 162 / 11 / 90 & $\mathbf{[+2.15,\, +5.90]}$ & Two generations under Codex \\
    GPT-6.2 Astra $-$ Claude Fable 5.2 & \textbf{+3.48} & 263 (88) & 141 / 3 / 119 & $\mathbf{[+1.20,\, +5.76]}$ & Significant Codex lead (\#3 vs.\ \#4) \\
    Claude Fable 5.2 $-$ GPT-6.2 Sol (Codex) & \textbf{+5.58} & 262 (88) & 180 / 1 / 81 & $\mathbf{[+3.46,\, +7.71]}$ & Significant margin (262 pairs) \\
    GPT-6.2 Sol (Codex) $-$ GPT-6.2 Sol (OpenCode) & +0.82 & 262 (88) & 129 / 3 / 130 & $[-1.02,\, +2.85]$ & Harness control; CI spans 0 \\
    GPT-6.2 Sol (Codex) $-$ Claude Opus 5.5 & \textbf{+3.89} & 262 (88) & 152 / 4 / 106 & $\mathbf{[+1.25,\, +6.53]}$ & Significant lead in half the time \\
    Claude Opus 5.5 $-$ Gemini 4 Neon & +1.85 & 261 (88) & 130 / 2 / 129 & $[-0.94,\, +4.72]$ & Ranks \#7 vs.\ \#8; CI spans 0 \\
    Gemini 4 Neon $-$ Gemini 4 Carbon & +0.54 & 260 (88) & 140 / 3 / 117 & $[-2.22,\, +3.35]$ & Within-family check; CI spans 0 \\
    Gemini 4 Carbon $-$ MiniMax M4 & \textbf{+11.38} & 261 (88) & 195 / 2 / 64 & $\mathbf{[+8.46,\, +14.31]}$ & Cliff separating top 9 from rest \\
    MiniMax M4 $-$ Qwen4-Max & \textbf{+2.49} & 262 (88) & 149 / 12 / 101 & $\mathbf{[+0.33,\, +4.67]}$ & Significant lead (\#10 vs.\ \#11) \\
    Qwen4-Max $-$ Kimi K3.1 Pro & +0.36 & 259 (87) & 123 / 8 / 128 & $[-2.22,\, +3.18]$ & Ranks \#11 vs.\ \#12; CI spans 0 \\
    Kimi K3.1 Pro $-$ Hunyuan Hy4 & $-$0.09 & 256 (87) & 128 / 9 / 119 & $[-2.63,\, +2.48]$ & Ranks \#12 vs.\ \#13; CI spans 0 \\
    GLM-5.4 $-$ DeepSeek V4.1F & +0.44 & 261 (88) & 144 / 11 / 106 & $[-1.41,\, +2.27]$ & Ranks \#14 vs.\ \#15; CI spans 0 \\
    MiMo V2.6 Pro $-$ Doubao Seed 2.1 & +1.40 & 245 (84) & 120 / 28 / 97 & $[-1.07,\, +3.70]$ & Ranks \#16 vs.\ \#17; CI spans 0 \\
    \bottomrule
  \end{tabularx}
\end{table}

\par\ifdim\dimexpr\pagegoal-\pagetotal\relax<8\baselineskip
  \newpage
\fi
\subsection{Token Usage, Tool Calls, and Runtime}
\label{app:cost}

\paragraph{Full-suite telemetry and harness efficiency.}
\Cref{tab:cost_comparison} reports per-run telemetry across all 264 scheduled trajectories ($88 \times 3$) for each of the \nummodels{} configurations, independently of the scoring-coverage denominators in \Cref{tab:stability,tab:pairwise_pk}. Gemini~4 Neon uses the fewest total tokens (16.66M), while GPT-6.2 Sol in Codex uses the fewest tool calls (94.0) and shortest runtime (88.5\,min). Running the identical GPT-6.2 Sol backbone in OpenCode instead of Codex raises mean tool calls by $7.9\times$ (739.1 vs.\ 94.0) and runtime by 45.5\% (128.8 vs.\ 88.5\,min) for virtually the same score (45.55 vs.\ 46.14). Token totals reflect API-billed usage aggregated across the main agent and any delegated subagents observed in each job---notably in Claude Fable~5.2 (62 of 264 runs) and MiniMax~M4 (79 of 264 runs)---while tool counts deduplicate identical logged invocations and runtimes measure end-to-end job wall-clock duration.

\paragraph{Comparison with Agents' Last Exam.}
We match configurations by model, harness, and reasoning effort on the official 122-task split of Agents' Last Exam (ALE)~\citep{sun2026ale,ale2026leaderboard}. For each match, we divide the ALE totals for runtime and output tokens by 122. Across the four matched configurations, mean runtime per task on \benchname{} is $2.1$--$8.4\times$ that on ALE, and mean output is $2.3$--$2.9\times$ as large. For example, GPT-6.2 Astra in Codex at maximum effort averages 122.0\,min and 119.0k output tokens on \benchname{}, compared with 21.3\,min and 40.9k on ALE.

\begin{table}[htbp]
  \centering
  \captionsetup{skip=3.5pt,font=omnicomp,justification=raggedright,singlelinecheck=false}
  \caption{\textbf{Per-task token usage, cache hit rate, deduplicated tool calls, and wall-clock runtime across all \nummodels{} configurations ($n=264$ trajectories each), with matched Agents' Last Exam (ALE) ratios.} \textbf{Tok}: mean total tokens in millions, including subagents. \textbf{Cache}: aggregate prompt-cache hit ratio. \textbf{Out}: mean output in thousands. \textbf{Tools}: mean deduplicated calls. \textbf{Time}: mean runtime in minutes. \textbf{Ratio (T / O)}: \benchname{} over 122-task ALE; a dash denotes no match. Bold marks lowest tokens, calls, and runtime. $^{\dagger}$GLM-5.4 cache rate covers the 48/264 runs that reported cache-usage fields.}
  \label{tab:cost_comparison}
  \scriptsize
  \setlength{\tabcolsep}{3.2pt}
  \renewcommand{\arraystretch}{1.12}
  \resizebox{\textwidth}{!}{%
  \begin{tabular}{l l r r r r r r r c}
    \toprule
    \rowcolor{LinkPanel}
    & & \multicolumn{5}{c}{\textbf{\benchname{} (88 Tasks, 3 Rounds)}} & \multicolumn{2}{c}{\textbf{ALE (122)}} & \textbf{Ratio} \\
    \cmidrule(lr){3-7} \cmidrule(lr){8-9} \cmidrule(l){10-10}
    \rowcolor{LinkPanel}
    \textbf{Model} & \textbf{Harness} & \textbf{Tok (M)} & \textbf{Cache} & \textbf{Out (k)} & \textbf{Tools} & \textbf{Time (m)} & \textbf{Out (k)} & \textbf{Time (m)} & \textbf{T / O} \\
    \midrule
    Claude Opus 5.6 & Claude Code & 37.12 & 88.9\% & 1048.3 & 588.7 & 221.6 & \textemdash & \textemdash & \textemdash \\
    GPT-6.3 Astra & Codex & 23.98 & 89.3\% & 113.8 & 253.8 & 235.1 & 50.2 & 28.0 & 8.4$\times$ / 2.3$\times$ \\
    GPT-6.2 Astra & Codex & 19.20 & 92.6\% & 119.0 & 139.5 & 122.0 & 40.9 & 21.3 & 5.7$\times$ / 2.9$\times$ \\
    Claude Fable 5.2 & Claude Code & 31.45 & 90.9\% & 980.5 & 266.4 & 224.3 & \textemdash & \textemdash & \textemdash \\
    GPT-6.2 Sol & Codex & 17.39 & 93.5\% & 94.8 & \textbf{94.0} & \textbf{88.5} & 39.6 & 22.7 & 3.9$\times$ / 2.4$\times$ \\
    GPT-6.2 Sol & OpenCode & 20.86 & 88.5\% & 169.4 & 739.1 & 128.8 & \textemdash & \textemdash & \textemdash \\
    Claude Opus 5.5 & Claude Code & 25.82 & 89.7\% & 482.1 & 249.6 & 183.1 & 176.5 & 87.1 & 2.1$\times$ / 2.7$\times$ \\
    Gemini 4 Neon & Antigravity & \textbf{16.66} & 93.8\% & 224.8 & 144.3 & 97.2 & \textemdash & \textemdash & \textemdash \\
    Gemini 4 Carbon & Antigravity & 28.16 & 72.8\% & 268.8 & 202.3 & 153.7 & \textemdash & \textemdash & \textemdash \\
    \midrule
    MiniMax M4 & OpenCode & 40.50 & 48.9\% & 794.6 & 375.2 & 211.8 & \textemdash & \textemdash & \textemdash \\
    Kimi K3.1 Pro & OpenCode & 25.54 & 90.1\% & 240.1 & 436.3 & 110.2 & \textemdash & \textemdash & \textemdash \\
    Qwen4-Max & Qoder CLI & 23.28 & 98.1\% & 143.7 & 167.5 & 189.0 & \textemdash & \textemdash & \textemdash \\
    Hunyuan Hy4 & OpenCode & 23.45 & 97.7\% & 172.4 & 253.5 & 129.2 & \textemdash & \textemdash & \textemdash \\
    GLM-5.4 & OpenCode & 22.25 & 74.6\%$^{\dagger}$ & 138.8 & 258.1 & 133.4 & \textemdash & \textemdash & \textemdash \\
    DeepSeek V4.1F & OpenCode & 42.24 & 98.1\% & 460.2 & 507.4 & 136.2 & \textemdash & \textemdash & \textemdash \\
    MiMo V2.6 Pro & OpenCode & 21.60 & 96.0\% & 422.3 & 242.8 & 148.4 & \textemdash & \textemdash & \textemdash \\
    Doubao Seed 2.1 & OpenCode & 31.84 & 96.5\% & 286.9 & 353.4 & 169.8 & \textemdash & \textemdash & \textemdash \\
    \bottomrule
  \end{tabular}}
\end{table}

\FloatBarrier
\subsection{Per-Task Performance Heatmap}
\label{app:heatmap}

\begin{figure}[p]
  \centering
  \includegraphics[width=\textwidth,height=0.86\textheight,keepaspectratio]{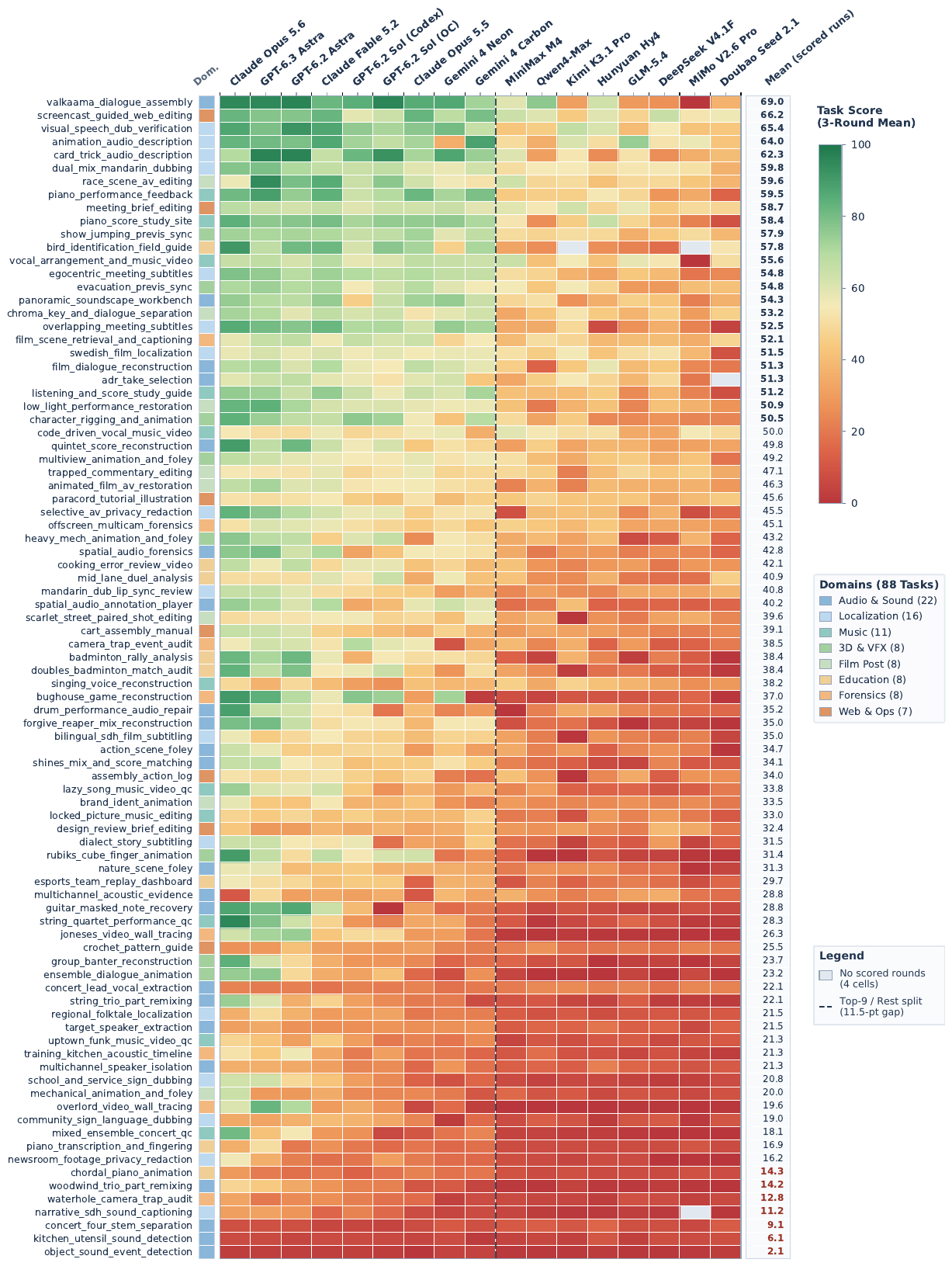}
  \captionsetup{skip=4pt,font=omnicomp,justification=raggedright,singlelinecheck=false}
  \caption{\textbf{Three-round mean score heatmap across \numtasks{} tasks and \nummodels{} configurations ($88 \times 17$).} Tasks are ordered by descending mean over all scored runs (right column, 69.0--2.1); columns follow \Cref{tab:domain_matrix}. Left color bands show the eight domains (\Cref{fig:stats}a), the dashed line marks the 11.5-point gap after rank~9, and four gray cells indicate task--configuration pairs with no scored rounds (1,492 populated cells across 4,447 scored runs).}
  \label{fig:heatmap_88x17}
\end{figure}

\Cref{fig:heatmap_88x17} shows scores across all \numtasks{} tasks and \nummodels{} configurations, covering 4,447 scored runs at a grand mean of 37.68. Top task means are 69.0 for \texttt{valkaama\_\allowbreak{}dialogue\_\allowbreak{}assembly}, 66.2 for \texttt{screencast\_\allowbreak{}guided\_\allowbreak{}web\_\allowbreak{}editing}, and 65.4 for \texttt{visual\_\allowbreak{}speech\_\allowbreak{}dub\_\allowbreak{}verification}. Lowest means are 9.1 for \texttt{concert\_\allowbreak{}four\_\allowbreak{}stem\_\allowbreak{}separation}, 6.1 for \texttt{kitchen\_\allowbreak{}utensil\_\allowbreak{}sound\_\allowbreak{}detection}, and 2.1 for \texttt{object\_\allowbreak{}sound\_\allowbreak{}event\_\allowbreak{}detection}. Only four tasks stay below 30 on every run, all in audio post-production: \texttt{object\_\allowbreak{}sound\_\allowbreak{}event\_\allowbreak{}detection} (8.3), \texttt{kitchen\_\allowbreak{}utensil\_\allowbreak{}sound\_\allowbreak{}detection} (14.3), \texttt{concert\_\allowbreak{}four\_\allowbreak{}stem\_\allowbreak{}separation} (18.9), and \texttt{concert\_\allowbreak{}lead\_\allowbreak{}vocal\_\allowbreak{}extraction} (26.1). All \numtasks{} tasks are scored; of the 1,496 task--configuration cells ($88\times 17$), 1,492 contain at least one scored round (1,469 with all three rounds scored and 23 partially scored), while four gray cells have no scored rounds across \texttt{adr\_\allowbreak{}take\_\allowbreak{}selection}, \texttt{narrative\_\allowbreak{}sdh\_\allowbreak{}sound\_\allowbreak{}captioning}, and \texttt{bird\_\allowbreak{}identification\_\allowbreak{}field\_\allowbreak{}guide}.

\FloatBarrier

\end{document}